\documentclass{article}

\usepackage{microtype}
\usepackage{graphicx}
\usepackage{subfigure}
\usepackage{booktabs} 

\usepackage{hyperref}

\usepackage[preprint]{icml2025}

\usepackage{amsmath}
\usepackage{amssymb}
\usepackage{mathtools}
\usepackage{amsthm}
\usepackage{enumitem}
\usepackage{longtable}
\usepackage{array}
\usepackage{float}

\usepackage[capitalize,noabbrev]{cleveref}

\theoremstyle{plain}

\theoremstyle{definition}

\theoremstyle{remark}

\usepackage[textsize=tiny]{todonotes}

\icmltitlerunning{Uncovering Multilingual Forward-Pass Representation Dynamics across LLMs}

\begin{document}

\twocolumn[
\icmltitle{Uncovering Multilingual Forward-Pass Representation Dynamics across LLMs}

\icmlsetsymbol{equal}{*}

\begin{icmlauthorlist}
    \icmlauthor{Ayu Purwarianti}{itb}
    \icmlauthor{Antonio Natthan Krishna}{itb}
    \icmlauthor{Wilson Tansil}{itb}
    \icmlauthor{Hanif Muhammad Zhafran}{itb}
    \icmlauthor{Muhammad Risqi Firdaus}{itb}
    \icmlauthor{Nur Ahmadi}{itb}
    \icmlauthor{Achmad Imam Kistijantoro}{itb}
    \icmlauthor{Rahmat Mulyawan}{itb}
    \icmlauthor{Dessi Puji Lestari}{itb}
    \icmlauthor{Mehdi Saligane}{brown}
    \icmlauthor{Gregory Kielian}{google}
\end{icmlauthorlist}

\icmlaffiliation{itb}{School of Electrical Engineering and Informatics, Institut Teknologi Bandung, Bandung, Indonesia}
\icmlaffiliation{brown}{Electrical and Computer Engineering, Brown University, Providence, Rhode Island, United States}
\icmlaffiliation{google}{Google Research, California, United States}

\icmlcorrespondingauthor{Ayu Purwarianti}{ayu@itb.ac.id}

\icmlkeywords{Large language model, interpretability analysis}

\vskip 0.3in
]



\printAffiliationsAndNotice{}  

\begin{abstract}
Interpretability studies of multilingual large language models (LLMs) have suggested a recurring layerwise hierarchy in which language-dependent signals dominate the early and late layers, while intermediate layers tend to encode more language-independent semantics. However, a systematic study that identifies where representations converge and diverge, particularly across diverse open-weight large language model families, remains limited. We analyze multilingual text representations from FLORES+ by extracting last-token activations across layers and measuring cross-lingual representational geometry using silhouette scores, complemented by dendrograms. We study 79 languages spanning diverse linguistic properties and evaluate 6 LLMs varying in architecture and property. We find that Residual Post-MLP representations yield clearer and more stable trajectories than other extraction points, making multilingual interpretability analysis more reliable. We also show that interactions among multilingual text representations depend on certain specific factors related to both the linguistic features of the inputs and the architectural design choices of the models. Our study establishes a foundation for large-scale model interpretability analysis and provides groundwork insights for the further development of large language models.
\end{abstract}
    
\section{Introduction}
\label{sec-introduction}
Recent advances in Large Language Models (LLMs) have enabled task-agnostic language processing, demonstrating strong multilingual capabilities across diverse linguistic contexts \citep{gemma3, qwen3, llama3}. These advancements are largely driven by the growing interpretability of language models, which has guided more effective model development. In multilingual settings, interpretability has proven particularly valuable for low-resource languages, allowing models to exhibit emergent cross-lingual transfer abilities even with minimal or no language-specific supervision \citep{democratizing-transfer-learning, unibridge-transfer-learning, investigating-transfer-learning}. Despite these impressive outcomes, the mechanisms that govern multilingual representations remain insufficiently explored.

Prior research has provided valuable insights into how LLMs encode linguistic information across layers. Several studies have shown that early and late layers tend to capture language-specific features, while the intermediate layers encode more general, language-agnostic semantic representations \citep{tang-language-specific-neurons, mondal-language-specific-neurons}. This phenomenon has inspired concepts such as the \textit{interlingua} and \textit{lingua franca} \citep{interlingua, lingua-franca}, which suggest the existence of an internal shared semantic space across languages. However, the extent to which representations from different languages merge, the order in which this merging occurs, and the factors that drive it are still open questions.

\begin{figure}[t]
    \centering
    \includegraphics[width=0.9\linewidth]{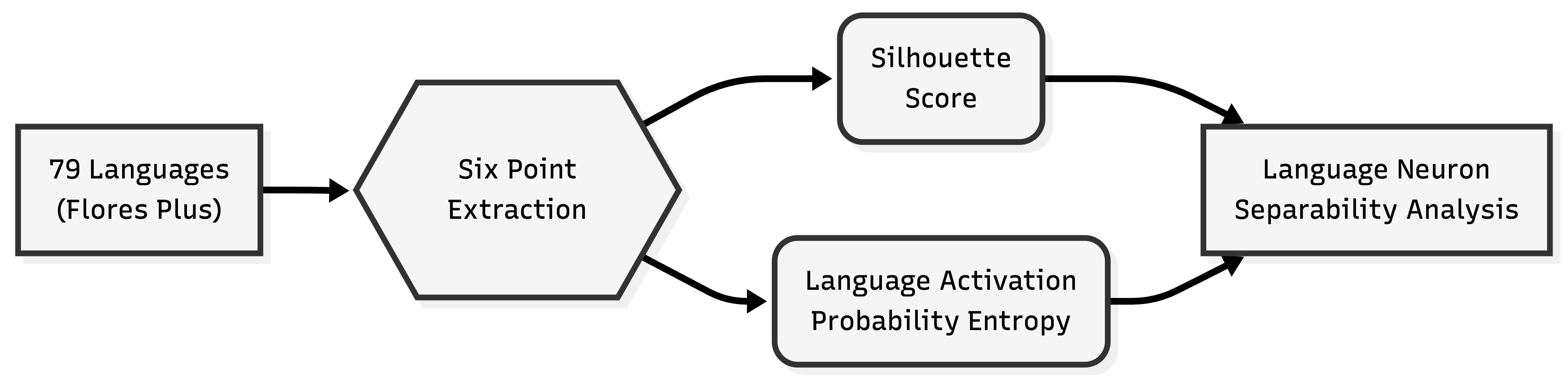}
    \caption{Representation analysis flow conducted in this study. \nocite{mermaid}}
    
    \label{fig:flow}
\end{figure}

In this study, we focus on analyzing the \textit{dynamics} of multilingual representations within LLMs, as shown in Figure~\ref{fig:flow}. Specifically, we investigate how representations from different languages converge during next-token generation when semantically equivalent multilingual inputs are provided. By extracting latent representations from multiple layers of the model, we examine how these representations evolve and merge using Cartesian mapping and quantitative similarity metrics.

We found several interesting patterns in multilingual representational spaces:
\begin{enumerate}[itemsep=0pt, topsep=0pt, leftmargin=*, before=\vspace{-\topsep}, after=\vspace{-\topsep}]
    \item We evaluate various extraction methodologies and demonstrate that the Residual Post-MLP representations at the last-token position provide the most robust latent space for multilingual analysis. We also establish the feasibility of using MLP Output and MLP Gate-Up Projections for neuron-level analysis via LAPE, while identifying Attention Output as the least favorable due to highly fluctuating trajectories.
    
    \item We show that the representational organization of LLMs aligns with prior work, where the early and late layers primarily consist of language-specific clusters, whereas intermediate layers exhibit higher degrees of agnosticity.
    
    \item We demonstrate that representational organization is heavily influenced surface properties (e.g., tokenization and script) rather than non-surface linguistic features (e.g., syntax, Joshi's class, or phonetics). Furthermore, we find that larger language family sizes correlate with lower representational separability.

    \item We demonstrate that interactions between specific languages during the forward pass are influenced by language family membership and shape their organization within the latent space.

    \item We observe that different language models tend to tokenize multilingual inputs in a similar manner, suggesting a convergence in tokenization strategies despite disparities in their respective training corpora.
\end{enumerate}
Our study provides valuable insights that strengthen the foundations of interpretability in multilingual processing.

\section{Related Works}
\label{sec-review}

\subsection{Language Agnostic Representation}
Language-agnostic representations aim to distill language-agnostic meaning from a sentence to create embedding that represents the meaning of the sentence. Previous studies show that representations generated by multilingual models are generally language-agnostic \cite{pires2019multilingual,libovicky-etal-2020-language}. Multilingual encoders, such as LASER3 \cite{heffernan2022bitext}, LabSE \cite{feng2022language} and SONAR  \cite{duquenne2023sonar} are developed to create text representations so that semantically similar sentences in any language will have similar representations. To measure language agnosticity, several approaches have been proposed. One common approach is the use of intermediate representations, such as an interlingua \citep{interlingua}, where inputs from different languages are trained to converge toward an ideal representation that captures a shared semantic space. Another approach relies on shared model weights or parameters, in which model states produced from related inputs in different languages are compared \citep{tang-language-specific-neurons}. This design encourages the model to generalize linguistic patterns into a unified computational representation. A third approach focuses on cross property transfer \citep{democratizing-transfer-learning, investigating-transfer-learning}, where training signals from one property are leveraged to benefit another, most notably in cross lingual transfer, in which knowledge learned from one language is transferred across linguistic boundaries. Each of these approaches contributes to different perspectives on the interpretability of language models and has enabled techniques such as model stitching \citep{model-stitching}, knowledge editing \citep{knowledge-editing}, etc.

\subsection{Language Specific Representation}
Several studies have highlighted the pivotal role of language specific representations in the internal dynamics of large language models. These works examine the ability of LLMs to process diverse linguistic inputs \citep{mteb}, the localization of language specificity within individual model components \citep{mondal-language-specific-neurons, tang-language-specific-neurons}, and structural variations across linguistic groups in representational space \citep{ranasinghe-musts}. Recent research shows that LLMs increasingly shift toward language specific subspaces in early and later layers to support final token prediction \citep{tang-language-specific-neurons}. Prior literature also identifies tokenization as a critical bottleneck for efficient inference, as it constitutes the earliest stage of language specific processing \citep{limisiewicz-tokenization}. Even when conveying identical semantics, different languages can yield substantially different sequence lengths, directly affecting both model performance and computational cost \citep{tokenization-unfair}. Language specific behavior further enable controllable generation by selectively deactivating specific neurons \citep{gurgurov-etal-2025-language} to steer the output produced by the model. Together, these findings suggest the presence of intrinsic structures within the representational space that encode language specific identities, enabling targeted intervention and control.

\subsection{Representation Similarity}
\label{subsec:rep-sim}

Representation similarity analysis is used to compare internal representations of neural networks across layers, inputs, or models. In multilingual language models, such analyses help assess how representations of different languages relate to each other when processing semantically equivalent inputs. Various metrics have been proposed to measure representation similarity, including correlation-based methods, kernel-based methods, and distance or clustering-based measures \cite{pmlr-v97-kornblith19a}. These metrics capture different aspects of similarity. Prior work commonly relies on pairwise similarity comparisons, for example between two languages or two layers at a time. While informative, this approach provides limited insight into the global organization of multilingual representation spaces when many languages are involved \cite{wu-dredze-2019-beto,libovicky-etal-2020-language}. This motivates the use of geometry and clustering-based perspectives to analyze how representations from multiple languages group and evolve across layers.

\section{Approaches}
\subsection{Representation Extraction}
To rigorously interrogate the internal neural dynamics of multilingual processing, we implement a ``white box'' methodological framework that moves beyond surface-level evaluation to analyze intermediate representations directly. We define a comprehensive Extraction Protocol (Appendix~\ref{appendix-sec-approach}) applied to the final token of each sequence, adhering to findings by \cite{zuhri2025predictingorderupcomingtokens,space-time} and our own empirical validation (Appendix~\ref{appendix-extraction-proof-of-concept}) that the last token yields optimal semantic performances. This protocol samples a baseline of five distinct components within each Transformer layer \cite{transformer-nips}: the Residual Pre-Attention, Attention Output, Residual Post-Attention, MLP Output, and Residual Post-MLP.

\paragraph{Adaptive Extraction for Neuron Specialization.} While these five baseline components suffice for global cluster analysis, they lack the granularity required for precise neuron-level metrics, which depend on access to specific uncompressed internal states. To obtain these states without compromising compatibility across diverse architectures, specifically regarding the Feed-Forward Network (FFN), we implement an adaptive extraction strategy:

\vspace{-10pt}
\begin{itemize}[noitemsep] 
    \item \textbf{Dense Models (6-Point Extraction):} We expand the protocol to include a sixth component, the \textit{Intermediate Gate Up-Projection}. This allows us to capture the individual neuron states before the down-projection layer compresses the information, a step strictly necessary for calculating our specialization metric (LAPE) in dense architectures. 
    
    \item \textbf{Mixture-of-Experts (MoE) Models (5-Point Extraction):} Conversely, for MoE models, we maintain the five-point protocol and utilize the aggregated \textit{MLP Output} for specialization calculations. We intentionally exclude intermediate expert projections because the dynamic routing mechanism creates sparse, non-static activation maps that render standard neuron-to-language mapping techniques incompatible. 
\end{itemize}

\subsection{Language Clustering based on Tokenization and Phonetics}

\textbf{Language Clustering by Tokenization}. To analyze the influence of tokenization on language representation, we formulate a similarity matrix based on the pairwise average Jaccard similarity~\citep{jaccard1912distribution}. Let $\mathcal{L} = \{l_1, l_2, \dots, l_M\}$ be the set of $M$ languages in our study.

First, we define the similarity between any pair of languages $l_u, l_v \in \mathcal{L}$. Let $\mathcal{D}_{uv} = \{(s_u^{(k)}, s_v^{(k)})\}_{k=1}^{N}$ be a set of $N$ parallel sentence pairs for these languages, and let $T(s)$ denote the set of unique tokens in sentence $s$. The pairwise average Jaccard similarity, $J(l_u, l_v)$, is defined as:

\begin{equation}
    J(l_u, l_v) = \frac{1}{N} \sum_{k=1}^{N} \frac{| T(s_u^{(k)}) \cap T(s_v^{(k)}) |}{| T(s_u^{(k)}) \cup T(s_v^{(k)}) |}
\end{equation}

We then construct the symmetric Jaccard similarity matrix $\mathbf{M}^J \in [0,1]^{M \times M}$, where each entry corresponds to the calculated similarity between language $u$ and language $v$:

\begin{equation}
    \mathbf{M}^J_{uv} = J(l_u, l_v)
\end{equation}

This matrix $\mathbf{M}^J$ serves as the basis for clustering. We first partitioned languages by script, as $\mathbf{M}^J_{uv} = 0$ if languages $l_u$ and $l_v$ use disjoint scripts. Within each script group, we performed hierarchical clustering using the average linkage method. To determine the optimal number of clusters, we evaluated cluster counts $k \in [2, 20]$ and selected the configuration that maximized the Silhouette Score~\citep{silhouette-score}. Finally, to quantify the consistency of clustering results across different models, we employ the Adjusted Rand Index (ARI)~\citep{hubert1985comparing}.

\textbf{Language Clustering by Phonetics}. For phonetic analysis, we converted all text to the International Phonetic Alphabet (IPA) using the Epitran library~\citep{epitran-lib}.\footnote{\url{https://github.com/dmort27/epitran}} We then constructed a distance matrix based on the Levenshtein distance~\citep{levenshtein-distance}.

Let $\Phi(s)$ represent the transformation of sentence $s$ into its IPA representation. The average Levenshtein distance between two languages, $D(l_u, l_v)$, is calculated as:

\begin{equation}
    D(l_u, l_v) = \frac{1}{N} \sum_{k=1}^{N} \text{Lev}(\Phi(s_u^{(k)}), \Phi(s_v^{(k)}))
\end{equation}

\noindent where $\text{Lev}(a, b)$ is the Levenshtein distance between character sequences $a$ and $b$. We aggregate these pairwise values into the language distance matrix $\mathbf{M}^D$:

\begin{equation}
    \mathbf{M}^D_{uv} = D(l_u, l_v)
\end{equation}

We applied hierarchical clustering to $\mathbf{M}^D$ and determined the optimal number of clusters using Ward's method. Due to coverage limitations in Epitran, we performed this analysis on 42 out of the 79 languages.

Full clustering results for both tokenization in phonetics are provided in Appendix~\ref{appendix-language-properties}.

\subsection{Evaluation Metrics}
We refer the "representation" of an input as the extracted activation values. We compare representations of multilingual inputs by measuring the similarity of their activation values at specific points in the processing pipeline (i.e., at particular layers) using two metrics:
\begin{enumerate}[itemsep=0pt, topsep=0pt, leftmargin=*, before=\vspace{-\topsep}, after=\vspace{-\topsep}]
    \item Clustering metric: We use the Silhouette Score \citep{silhouette-score} to quantify whether the representations of two languages tend to merge or remain distinct in representation space. This metric evaluates the geometric separability of the clusters, a higher score indicates strong language specificity, while a lower score suggests a shared, language-agnostic representation.
   \item Specialization metric: We employ LAPE (Language Activation Probability Entropy) \cite{gurgurov-etal-2025-language, tang-language-specific-neurons} to quantify the degree of language-specific information encoded in model neurons. LAPE measures the entropy of activation probabilities across different languages, providing insights into how specialized or generalized the representations are at various layers. Building on these identified language-specific neurons, we further quantify the functional overlap between language pairs using neuron overlap ratio: \begin{equation}
    \text{Overlap}(A, B)^{(l)} = \frac{|\mathcal{N}_A^{(l)} \cap \mathcal{N}_B^{(l)}|}{D^{(l)}}
    \end{equation}
    \noindent where $\mathcal{N}_A^{(l)}$ and $\mathcal{N}_B^{(l)}$ denote the sets of language-specific neurons for languages $A$ and $B$ at layer $l$, $|\cdot|$ represents the cardinality of the set intersection and $D^{(l)}$ is the total number of neurons in layer $l$, the universal set.
\end{enumerate}
Using these two metrics, we conduct large-scale comparisons across 79 languages. This combination allows us to capture both the geometric separability of languages in the vector space and the degree of neuron-level specialization assigned to specific languages. Together, they provide a robust quantitative foundation for determining how models manage the trade-off between universal representation and language-specific encoding.


\subsection{Experimental Setup}
\textbf{Models}. We evaluate our framework on six multilingual Large Language Models (LLMs) selected to maximize architecture diversity. These models span a wide range of parameter scales (2.7B to 20B), density types (Dense and Mixture-of-Experts), attention mechanisms (Sliding-Window and Global), and normalization strategies (Pre-LN and Peri-LN). This diversity allows us to systematically investigate how different architectural choices impact multilingual representation dynamics. Appendix~\ref{appendix-model-properties} provides a complete list of the models used.

\textbf{Datasets}. To ensure broad linguistic coverage, we utilize the FLORES+ dataset \cite{perez-ortiz-etal-2024-expanding}. We select a representative subset of 79 languages (Appendix~\ref{appendix-language-family}) that span diverse linguistic families, scripts, and resource levels to comprehensively evaluate multilingual representation dynamics. This selection allows us to capture a wide range of linguistic phenomena while maintaining computational feasibility for large-scale analysis.

\textbf{Experiment Procedures}. Our analysis follows a four-stage hierarchical workflow designed to disentangle the drivers of multilingual representation. Details of the experimental procedures are provided in Appendix~\ref{appendix-procedure}.
\begin{figure}[t]
    \centering
    \includegraphics[width=0.90\linewidth]{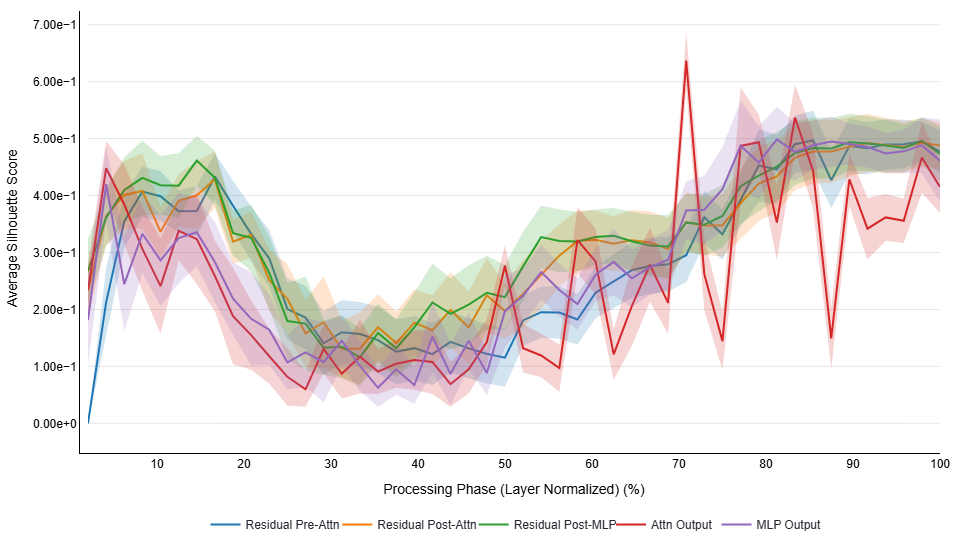}
    \caption{Average Silhouette Scores across all language pairs of gemma-3-12b-it.}
    \label{fig:ext-point-silhouette-gemma}
\end{figure}
\section{Interpreting Forward-Pass Representation Dynamics}
\label{sec-results}

\subsection{Best Extraction Point Selection}
\label{sec:best-extraction-point-selection}

Across all five extraction points, we observed that most components follow a trend similar to the Residual Post-MLP. Consequently, we selected the Residual Post-MLP as our primary extraction point, as it represents the layer's final output and serves as an effective proxy for the other components. In contrast, the Attention Output shows a significantly different pattern, so we analyze it separately to capture its unique dynamics. Figure~\ref{fig:ext-point-silhouette-gemma} supports these decisions, clearly showing the shared path of the residual components versus the distinct behavior of the attention mechanism. Full results for other LLMs are listed in Appendix~\ref{appendix-ext-point-selection}.

\begin{figure}[t]
    \centering
    \includegraphics[width=0.90\linewidth]{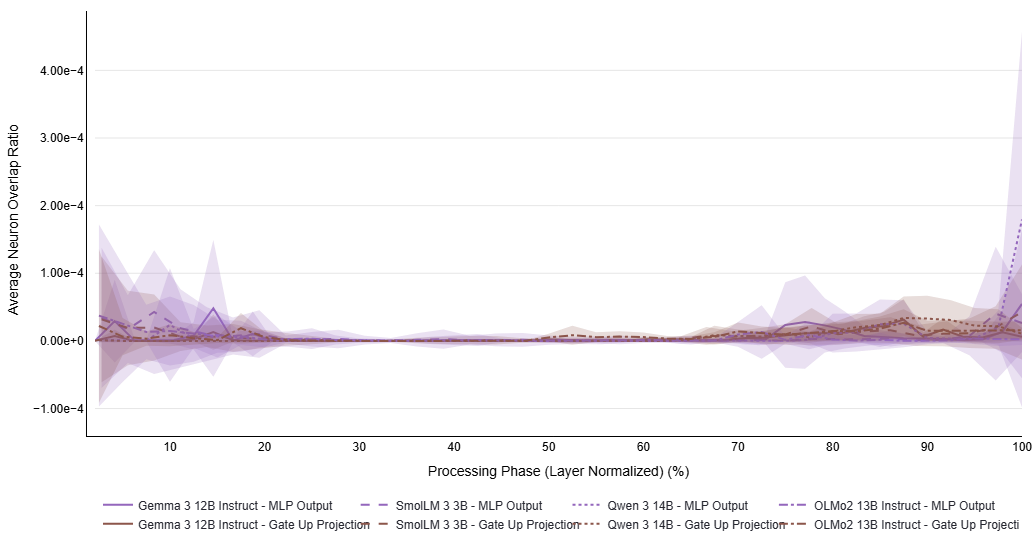}
    \caption{Average Neuron Overlap Ratio across all language pairs for all Dense (non-MoE) LLMs in Intermediate Gate Up-Projection and MLP Output extraction point.}
    \label{fig:ext-point-lape-gate}
\end{figure}

For our specialization metric (LAPE), we confirmed that extraction points are interchangeable for dense models. As shown in Figure~\ref{fig:ext-point-lape-gate}, the Average Neuron Overlap Ratio from the \textit{Intermediate Gate Up-Projection} (brown lines) and the \textit{MLP Output} (purple lines) is nearly identical across all dense architectures. This close match confirms that the MLP Output preserves the key specialization dynamics of the internal neurons. This justifies using it as a reliable proxy for Mixture-of-Experts (MoE) models, where the intermediate gate projection is often sparse or inaccessible.

However, when we expanded this analysis to the full set of models in Figure~\ref{fig:ext-point-lape-mlp}, we found a notable exception. While most models display similar stability and overlap patterns, \textbf{GPT-OSS-20B} exhibits a distinct, highly fluctuating pattern. This suggests that its internal representations function differently from the standard Dense and MoE architectures in our study, a phenomenon we investigate further in Section~\ref{subsec:gpt-oss-anomaly-result}.

\begin{figure*}[t]
    \centering

    \subfigure[]{
        \includegraphics[width=0.48\textwidth]{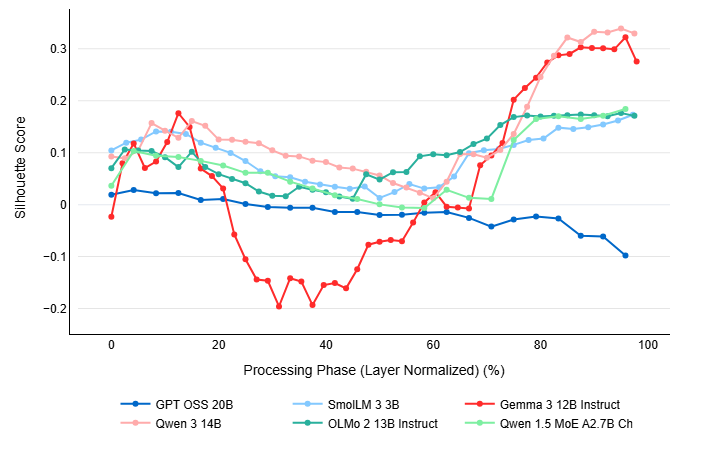}
        \label{fig:lang-factor-silhouette}
    }
    \hfill
    \subfigure[]{
        \includegraphics[width=0.48\textwidth]{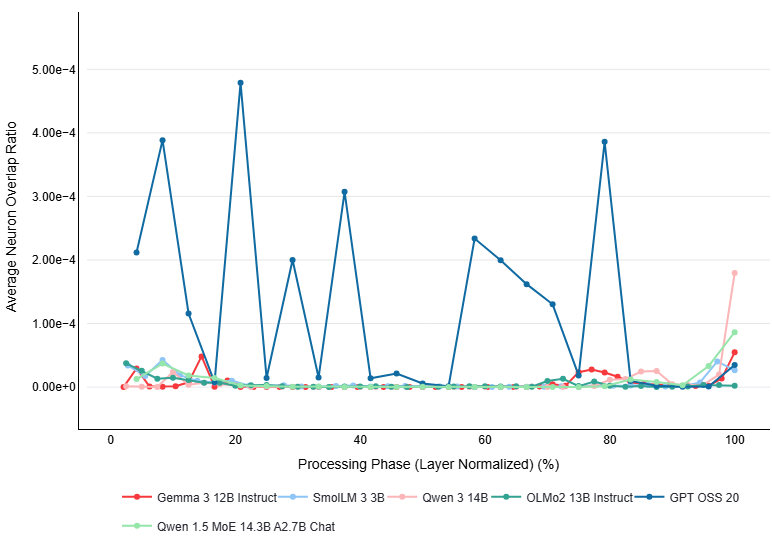}
        \label{fig:lang-factor-overlap}
    }

    \caption{Analysis of Language Dependency. (a) The Silhouette scores showing the separation distance of language clusters across layers. (b) The Neuron Overlap Ratio across layers.}
    \label{fig:lang-factors-comparison}
\end{figure*}

\subsection{Language Dependency}
\label{sec:lang-dependency}

Based on the results shown in Figure~\ref{fig:lang-factors-comparison}, we observe that most LLMs follow a U-shaped pattern when activations are grouped by language. The initial layers (0--20\%) and the final layers (70--100\%) display relatively high Silhouette scores. This indicates that the activation patterns in these regions are distinct and strongly language-dependent. In contrast, the middle layers (20--70\%) show significantly lower scores. This drop suggests that representations become language-independent and aligned across languages in the middle of the network, before separating again in the final layers to generate language-specific output. We observe a consistent trend in the Neuron Overlap Ratio, where the early and late layers also show signs of higher language dependency. A notable exception is GPT OSS 20B, which maintains low separability throughout and diverges from the U-shaped pattern in the final layers. This behavior suggests it may rely on a different architectural approach for handling multilingual representations.

\subsection{Impact of Linguistic Properties}
\label{sec:lang-properties}

\subsubsection{Language Family Factors}
\label{subsec:lang-family-factors}
\begin{figure}[t]
    \centering
    \includegraphics[width=0.90\linewidth]{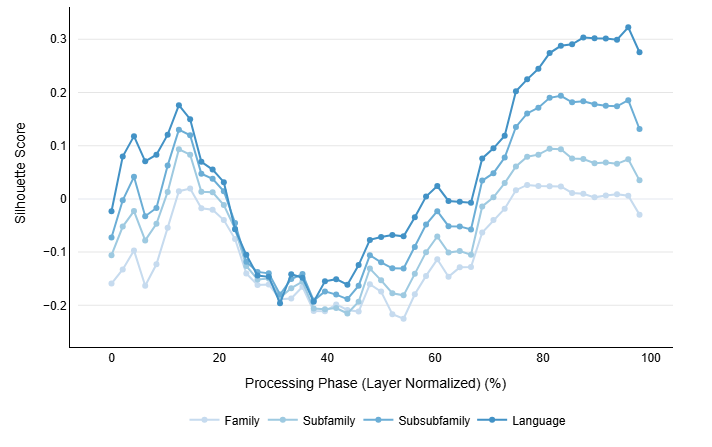}
    \caption{Language Family vs Subfamily vs Subsubfamily vs Language Representation Separability of gemma-3-12b-it.}
    \label{fig:langfam-factor-silhouette}
\end{figure}

We examine language separability based on family membership, as listed in the Appendix~\ref{appendix-language-family}. As illustrated in Figure~\ref{fig:langfam-factor-silhouette}, larger language families tend to exhibit lower separability, despite the fact that family membership being defined according to linguistic similarity in linguistic studies. The most specific categorization, separation by language label, shows the highest separability. As each label contains more languages, the degree of separability decreases. This suggests that, although representations within language models tend to cluster by language, these clusters are not organized according to language family membership. LLMs do not care about language family as language family do not help LLMs to organize its representation based on this factor. Full results for other LLMs are listed in Appendix~\ref{appendix-family-factor-language}.

\

\subsubsection{Surface Textual Property Factors}
\label{subsec:textual-property-factors}

\begin{figure}[t]
    \centering
    \includegraphics[width=0.82\linewidth]{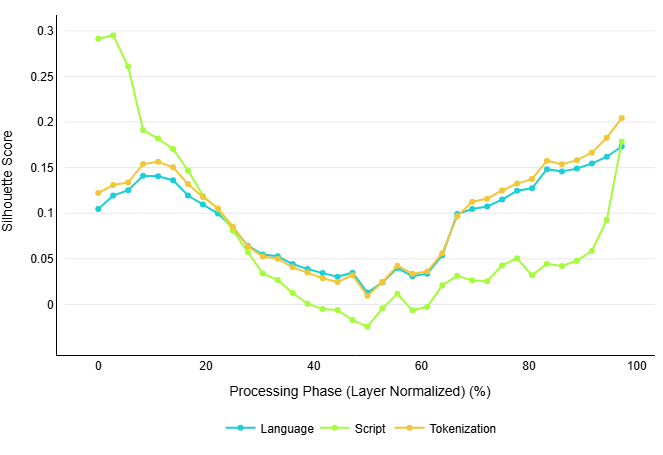}
    \caption{Surface Textual Property Effect on Representation Separability of SmolLM3-3B.}
    \label{fig:textual-factors-comparison}
\end{figure}

We define surface textual properties as text features directly visible to LLMs during the forward pass. We analyze how language script and model-specific tokenization affect representation separability. Overall (see Figure~\ref{fig:textual-factors-comparison}), surface textual properties exhibit a consistent layerwise pattern: early and late layers tend to encode more specific information (e.g., script- or tokenization-specific), while middle layers are more agnostic to these factors. This pattern resembles the language-cluster behavior described in Section~\ref{sec:lang-dependency}, suggesting that the organization of language clusters in early and late layers is strongly influenced by the surface properties of the input.

Although these factors follow a similar layerwise trend to language-specific clustering, their impacts differ in magnitude. Script-based clusters are more dominant in early layers than in late layers. Notably, in SmolLM, script-based clustering in early layers exceeds language-specific clustering performance. In contrast, tokenization-based clusters exhibit performance closer to language-specific clusters and become slightly more dominant in late layers than in early layers. In SmolLM, tokenization-based clustering even outperforms language-specific clustering. This suggests that language processing in LLMs is strongly influenced by the tokenization scheme. Despite differences in tokenizer designs across models, all LLMs exhibit the same overall pattern. Full results for other LLMs are listed in Appendix~\ref{appendix-textual-property}.


Script and tokenization are tightly connected because the properties of a writing system directly constrain how text can be segmented into tokens. Script represents fixed orthographic characteristics of a language, whereas tokenization is an algorithmic process that depends on the tokenizer design. The higher representation separability observed for script-based clustering suggests that orthographic cues are strongly captured in early representations. As processing progresses to deeper layers, algorithmic properties introduced by tokenization can be preserved throughout the forward pass. This indicates that language processing in LLMs is strongly influenced by tokenization behavior.

\subsubsection{Non-Surface Textual Property Factors}
\label{sec:non-textual}
We define non-surface textual properties as text features that are not directly visible to LLMs during the forward pass. We assess the impact of three non-surface factors, phonetic similarity, Joshi class indicating resource level, and syntactic properties, on representation separability. As shown in Appendix~\ref{appendix-non-textual-property}, these factors exhibit limited influence on representation separability across layers, with silhouette scores close to zero. The weak clustering performance observed for non-surface properties suggests that LLM representations are not primarily organized according to linguistic attributes that are not explicitly encoded in the input text. Unlike surface properties such as script or tokenization, non-surface factors must be inferred indirectly from surface forms, which are the only signals available to LLMs, and this indirectness may dilute their influence on representation geometry.
\subsection{Language Grouping Patterns}
\label{sec:lang-group-pattern}
We investigate which languages tend to group together in the representation space and identify recurring cross-lingual grouping patterns. By analyzing hierarchical dendrograms generated from layer-wise activations (see Appendix~\ref{appendix-dendrograms-lang-group}), we identify recurring grouping patterns that deviate from language family membership defined in Appendix~\ref{appendix-language-family}, suggesting that LLMs organize languages based on linguistic properties rather than purely family membership status.

Based on the analysis in Section~\ref{sec:lang-dependency}, we observe that gpt-oss exhibits a distinct pattern compared to the others, while the remaining five LLMs show similar behavior. Consequently, we treat gpt-oss as an outlier and select Gemma 3 as a representative of the majority, assuming it reflects the patterns of the other four models.

We analyzed the hierarchical clustering structure at Layers 5, 20, and 45 of the Gemma 3 model (48 total layers) and Layers 2, 12, and 21 of the GPT-OSS model (24 total layers). These layers were selected to represent early, middle, and late stages of processing based on the U-shaped separability trends observed in Section~\ref{sec:lang-dependency}. The progression reveals a clear evolution from surface-level orthographic features in early layers to deeper syntactic and semantic abstractions in later layers, before shifting back to orthographic features for generation purposes.

\paragraph{Majority Trajectory (Gemma 3).}
The dendrograms for Gemma 3 (see Figure~\ref{fig:dendrogram-gemma-silhouette}) visually confirm the linguistic shift driving the quantitative metrics.

\vspace{-10pt}
\begin{itemize}
    \item \textbf{Early Layers (L5):} Clustering is driven primarily by script and surface form rather than linguistic lineage. For instance, Urdu and Arabic cluster tightly together despite distinct linguistic lineages (Indo-European vs. Afro-Asiatic), largely due to their shared script.
    \item \textbf{Middle Layers (L20):} The deep hierarchical structure flattens, effectively minimizing the distance between all languages. As strict script boundaries fade, the model shifts from analyzing writing systems to representating a shared, universal meaning. This is shown where the South Asian cluster consolidates diverse scripts into a single semantic block, despite using distinct scripts such as Devanagari (Hindi, Marathi), Arabic (Urdu), and Dravidian (Tamil, Kannada).
    \item \textbf{Late Layers (L45):} In the late layer, the model tightens specific clusters to prepare token generation. This is evident in the Austronesian family (Indonesian, Malay, Javanese) forming a discrete, isolated branch clearly separated from the Indo-European cluster. This confirms that the final representations are organized by vocabulary and linguistic typology rather than surface script.
\end{itemize}

\paragraph{The Anomalous Trajectory (GPT-OSS).}
A comparative analysis reveals the structural root of GPT-OSS's anomalous performance. Unlike Gemma 3, which exhibits a clear evolution from script-based to family-based clustering, GPT-OSS fails to form distinct linguistic subgroups in its deeper layers. 

Comparing the late-stage representations (Figure~\ref{fig:dendrogram-layer45-gemma-silhouette} vs. Figure~\ref{fig:dendrogram-layer20-gpt-silhouette}), the difference is striking. While Gemma 3 successfully isolates language families, GPT-OSS exhibits a collapsed structure. Linguistically distinct languages (e.g., Vietnamese, German, Turkish) are merged into a single, heterogeneous super-cluster. The only clearly separated branches correspond to languages with unique scripts (e.g., Lao, Khmer), suggesting that GPT-OSS relies heavily on surface-level tokenization features throughout its depth and fails to learn the higher-level typological relationships required for clean language separation.

\subsection{Impact of Model Properties}
\label{}
\subsubsection{Attention Output Extraction Point}

\begin{figure}[t]
    \centering
    \includegraphics[width=0.90\linewidth]{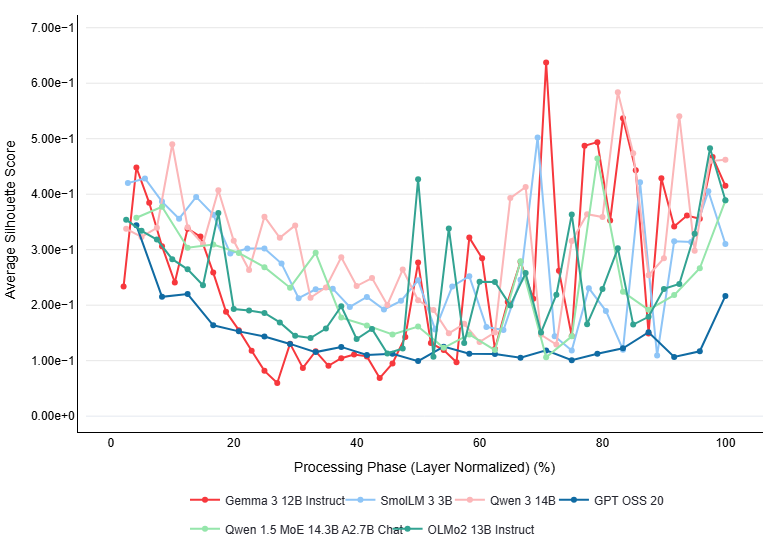}
    \caption{Average Silhouette Score of the activations extracted from Attention Output position, grouped by LLM. gpt-oss-20b are relatively more stable than the others.}
    \label{fig:attn-out-silhouette-gpt}
\end{figure}

As shown in Figure~\ref{fig:attn-out-silhouette-gpt} and Section~\ref{sec:best-extraction-point-selection}, activations from the Attention Output position are highly unstable, fluctuating sharply across the layers. Unlike the smoother trajectories seen in other extraction points, the Attention Output scores oscillate rapidly, likely reflecting the immediate impact of attention heads processing specific tokens before residual stream integration. Despite this noise, a slight U-shaped trend is still visible, matching the language-dependency patterns discussed in Section~\ref{sec:lang-dependency}. A clear exception is GPT OSS 20B, which shows a much more stable score compared to the other models. This difference is analyzed in detail in Section~\ref{subsec:gpt-oss-anomaly-result}. Each model variant of attention mechanism are listed in Appendix~\ref{appendix-model-properties}.

\subsubsection{Tokenizer}

\begin{figure}[t]
    \centering
    \includegraphics[width=0.90\linewidth]{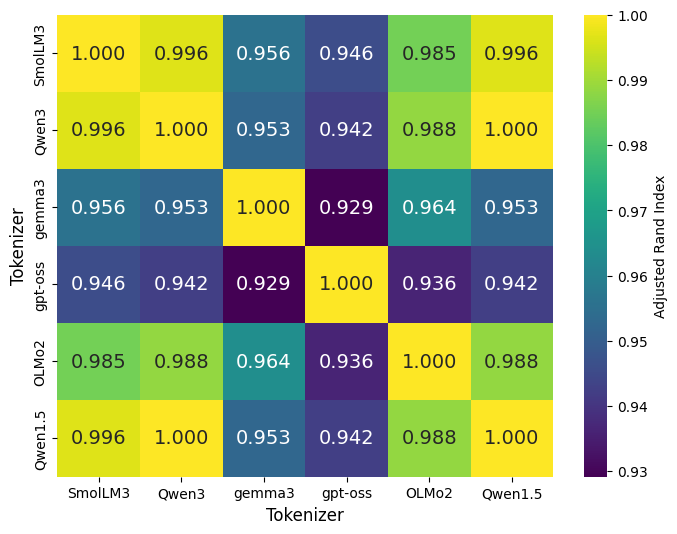}
    \caption{Heatmap of Adjusted Rand Index (ARI) between Tokenization-based Language Clusters.}
    \label{fig:tokenization-heatmap-ari}
\end{figure}

As discussed in Section~\ref{subsec:textual-property-factors}, clusters derived from tokenization characteristics show performance trends similar to language-specific clusters, particularly in the later layers. In Figure~\ref{fig:tokenization-heatmap-ari}, we compare the language clustering results produced by the tokenizers of different models. We find that these clusterings are highly consistent across all models, with Adjusted Rand Index (ARI) scores ranging from 0.929 to 1.000. This high agreement indicates that different models tend to tokenize languages in fundamentally similar ways. This similarity explains why the tokenization-based clusters discussed in Section~\ref{subsec:textual-property-factors} exhibit consistent patterns across models and closely mirror the layer-wise progression of language-based clustering. Full details on the tokenizer information of each models are included in Appendix~\ref{appendix-model-properties}.

\section{Discussion}
\subsection{GPT-OSS Anomaly Results}
\label{subsec:gpt-oss-anomaly-result}
Our analysis reveals a distinct behavioral anomaly in the \textbf{GPT-OSS-20B} model, which deviates significantly from the representational trends observed in other architectures. While most models in our study exhibit a clear ``split-merge-split'' pattern, characterized by high distinctness in early layers, convergence in intermediate layers, and divergence in final layers, GPT-OSS-20B maintains a merged trajectory through to the final layers.

We hypothesize that this discrepancy stems from the absence of standard ``attention sinks''. Instead of utilizing dedicated sink tokens to absorb excess attention scores, GPT-OSS-20B employs an implementation based on Evan Miller's ``Off-by-one'' mechanism with a learned parameter \cite{openai2025gptoss120bgptoss20bmodel}. This compensatory mechanism likely alters the probability mass distribution across neurons, effectively masking the geometric separability of language clusters in the final layers and skewing standard entropy-based metrics like LAPE. However, confirming the precise causal link between this attention stabilization mechanism and the observed lack of representational divergence requires further ablation studies.

\subsection{Representation Quality}

We observe that the organization of representations during the forward pass remains largely consistent across several factors. This phenomenon is particularly intriguing given the substantial performance disparities typically reported in benchmarks associated with these factors:

\begin{itemize}[]
    \item \textbf{Joshi Class:} The absence of clear organization with respect to Joshi class is particularly interesting, as prior work has consistently shown that high-resource languages tend to have an advantage and perform better across downstream tasks. Although Joshi class does not directly reflect the exact proportion of data used to train the models, this observation suggests that resource level and the quality of model understanding for specific languages are not directly reflected in the organization of representation space.
    
    \item \textbf{Model Architecture:} Fundamental architectural differences that influence model performance across benchmarks include variations in attention mechanisms, such as sliding-window versus global attention, connection types, such as Mixture-of-Experts versus dense architectures, and normalization strategies, including Pre-LN, Post-LN, and Peri-LN. Despite these differences, our results show that models organize their representations in broadly similar ways. This raises the question of how such architectural variations lead to substantially different benchmark performances.
    
    \item \textbf{Training Emphasis:} The models studied also differ in training emphasis, highlighting distinct capabilities. These include differences between reasoning-oriented models, such as Qwen3, and non-reasoning models, as well as between monolingual models, such as OLMo, and multilingual models. Despite these differences, our analysis reveals only minor variations in representation organization across models.
\end{itemize}
\vspace{-10pt}

The lack of a strong organizational tendency in representation space across these factors raises important questions about how representation quality should be assessed and how models can be trained to move closer to an ideal representation.

\section{Conclusion}
\label{sec-conclusion}
Our study provides fundamental insights into the representation dynamics of LLMs during the forward pass. We show that representation organization is strongly influenced by language identity and surface properties of the input, while exhibiting limited sensitivity to non-surface features. We further analyze how certain languages tend to form closer relationships in representation space and demonstrate how architectural choices affect these organizational patterns. Overall, our findings motivate important discussions on representation quality and interpretability. We encourage further exploration in this area, as this line of research is still in its early stages. Our work opens new possibilities for understanding representation learning and interpretability, with implications for more efficient inference and the development of future language models.



\section*{Impact Statement}
This work advances the understanding of how multilingual large language models organize information internally during the forward pass, shedding light on the relationship between linguistic properties, architectural choices, and representation geometry. By identifying consistent layerwise patterns across models and revealing deviations caused by architectural mechanisms such as attention stabilization, our findings provide insights for both interpretability research and model design. The observation that surface properties dominate representation organization, while non-surface factors play a limited role, challenges common assumptions about resource-level advantages and invites rethinking how representation quality should be evaluated. More broadly, our approach offers a scalable framework for probing representation dynamics across models and languages, with potential implications for building more interpretable, robust, and efficient multilingual language models.

\bibliography{example_paper}
\bibliographystyle{icml2025}

\newpage
\appendix
\onecolumn

\section{Schematic of the Six Point Extraction Protocol}
\label{appendix-sec-approach}
\begin{figure*}[h]
    \centering
    \subfigure[Peri-Layer Normalization]{
        \includegraphics[trim=0cm 9cm 1cm 1cm, clip, width=0.48\textwidth]{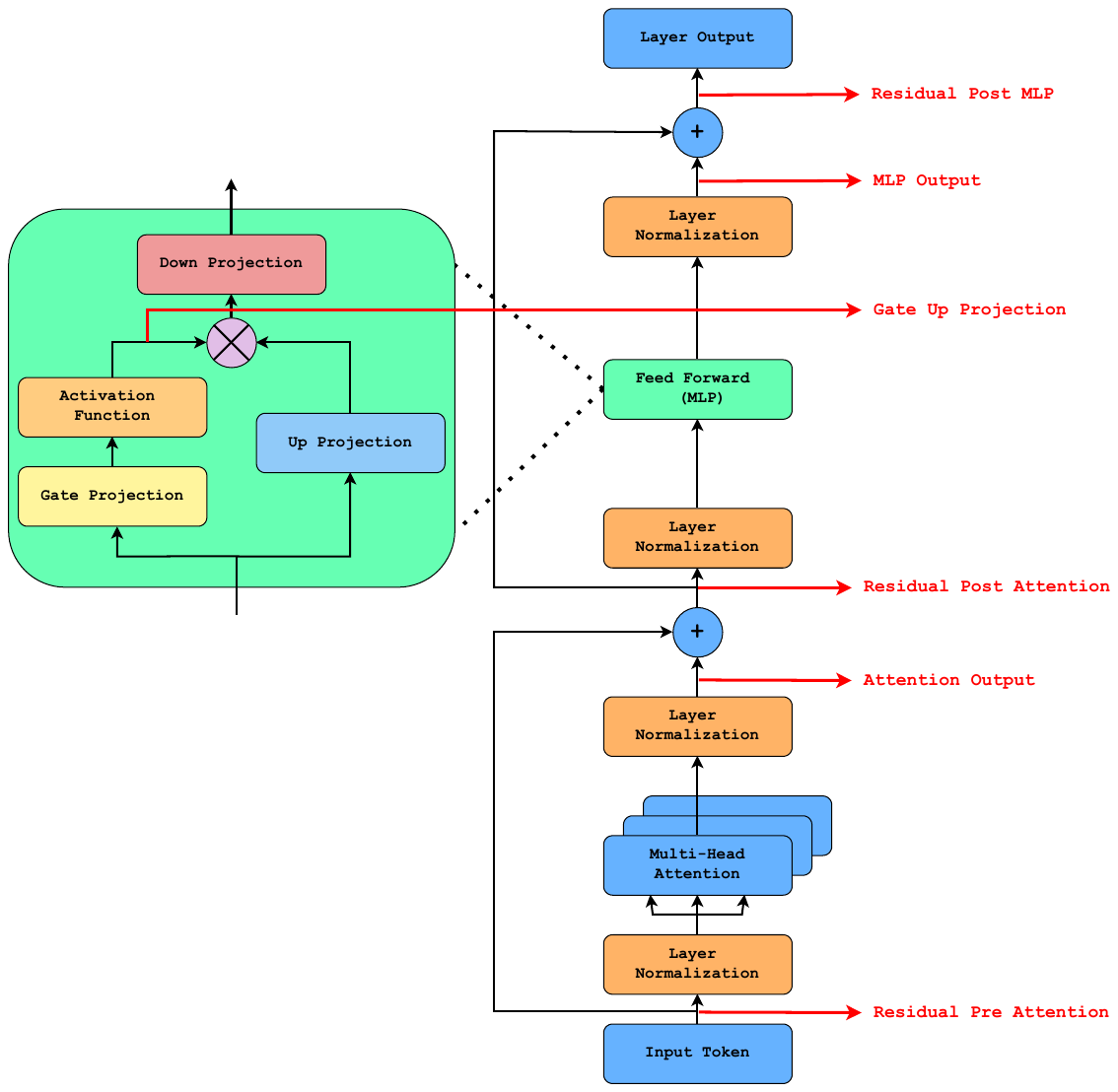}
        \label{subfig:extraction-point-peri-ln}
    }
    \hfill
    \subfigure[Pre-Layer Normalization]{
        \includegraphics[trim=0cm 9cm 1cm 1cm, clip, width=0.48\textwidth]{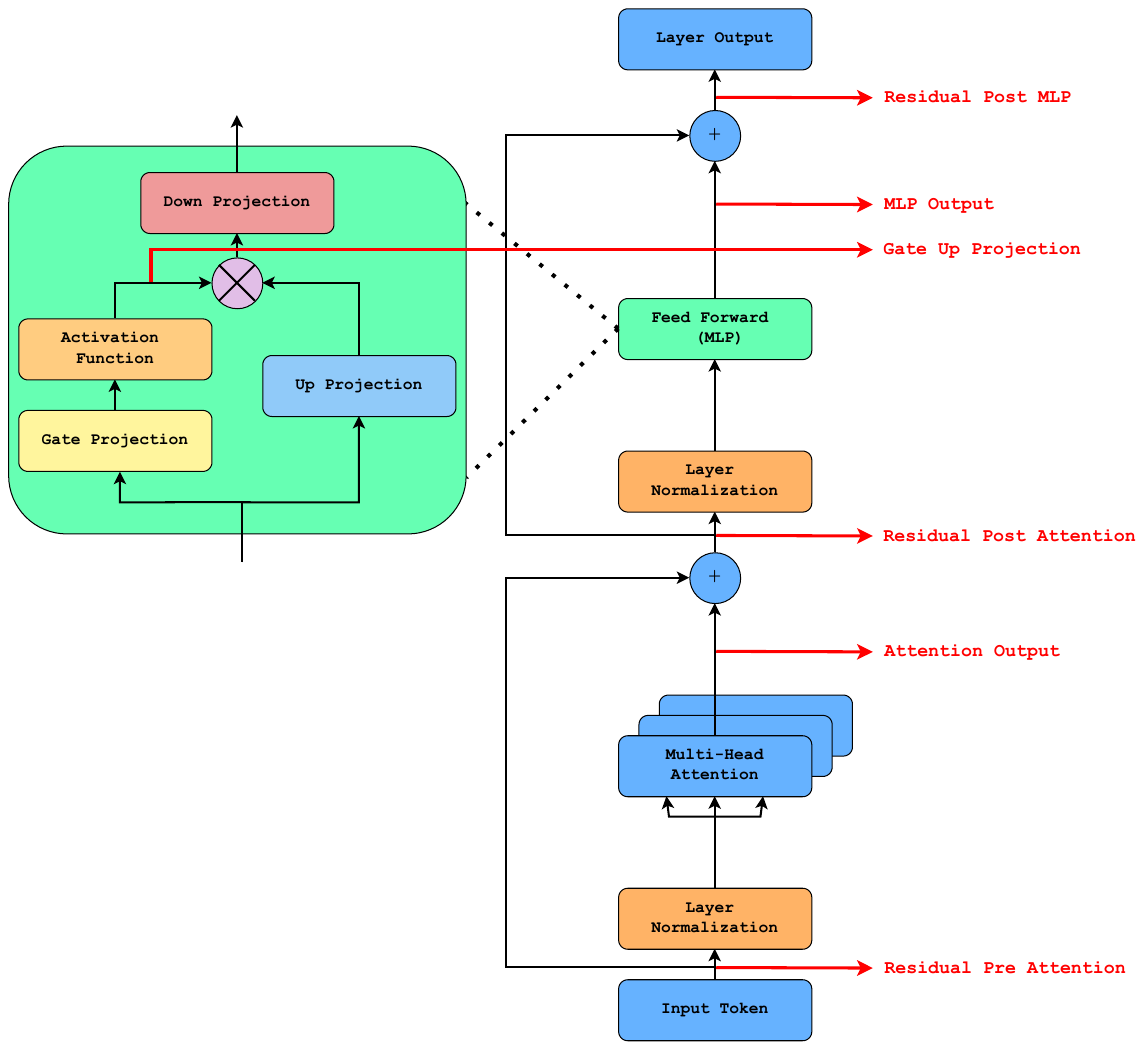}
        \label{subfig:extraction-point-pre-ln}
    }
    \caption{Schematic of the Six Point Extraction Protocol across architectures. The red labels indicate the specific location where the activation values are harvested for analysis. (a) The Peri-LN configuration. (b) The Pre-LN configuration.}
    \label{fig:extraction-point}
\end{figure*}

\section{Extraction Proof of Concepts}
\label{appendix-extraction-proof-of-concept}

\begin{table}[h]
    \centering
    \caption{Comparison of activation visualizations across model families}
    \label{tab:model_comparison}
    
    \small
    \begin{tabular}{m{1.0cm} m{1.0cm} c c c c }
        \toprule
        \textbf{Mode} & \textbf{Extraction Point} & \textbf{Gemma} & \textbf{Qwen} & \textbf{Aya} & \textbf{Llama} \\
        \midrule
        
        Mean & 
        Post Layer Output & 
        \includegraphics[width=0.16\linewidth]{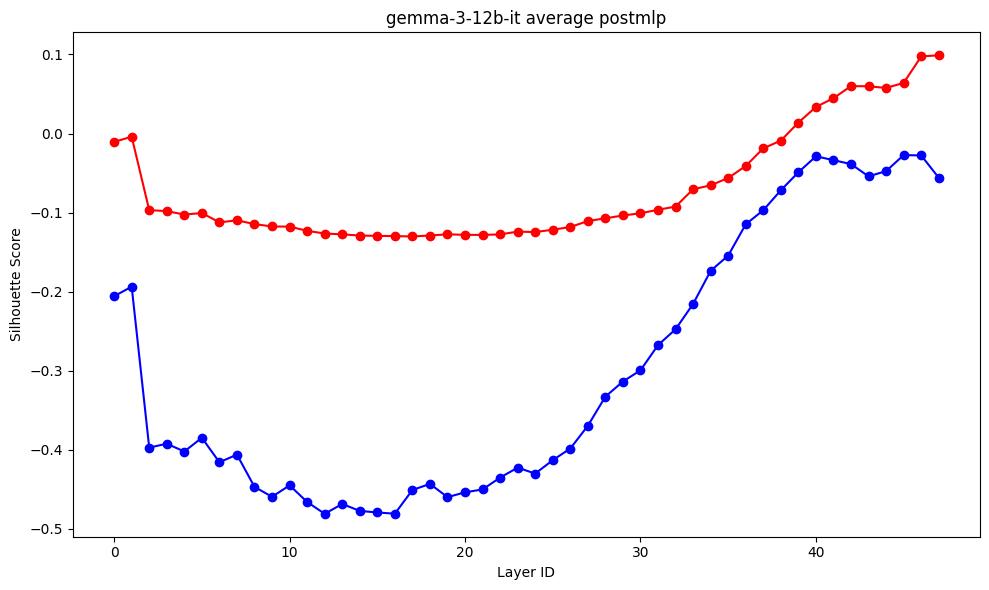} & 
        \includegraphics[width=0.16\linewidth]{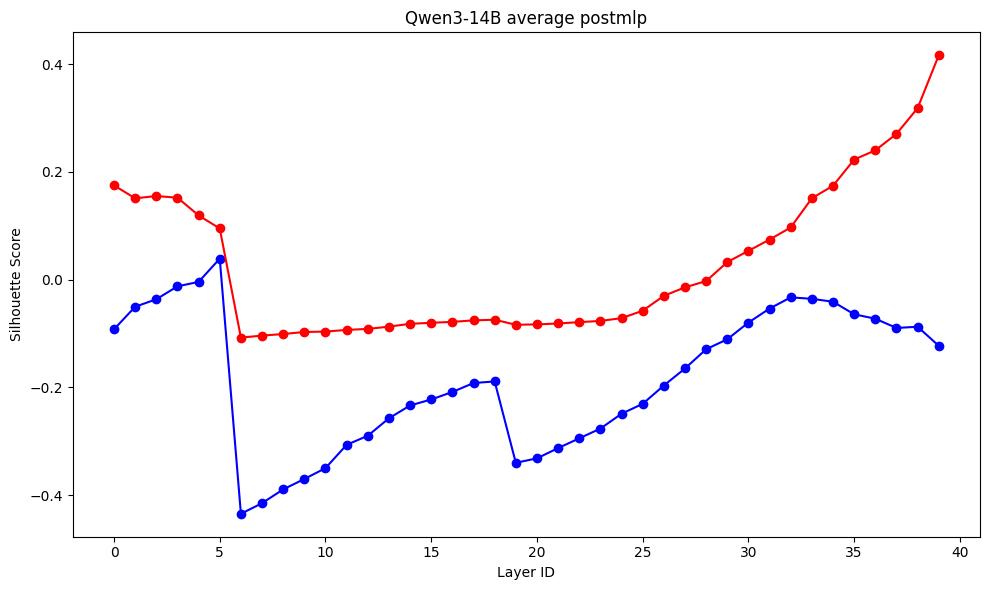} & 
        \includegraphics[width=0.16\linewidth]{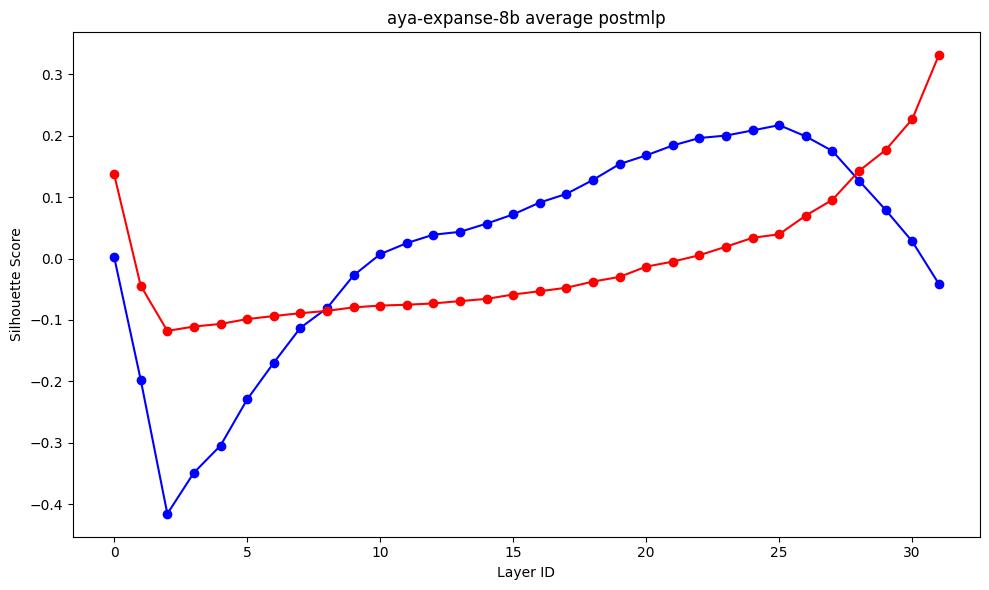} & 
        \includegraphics[width=0.16\linewidth]{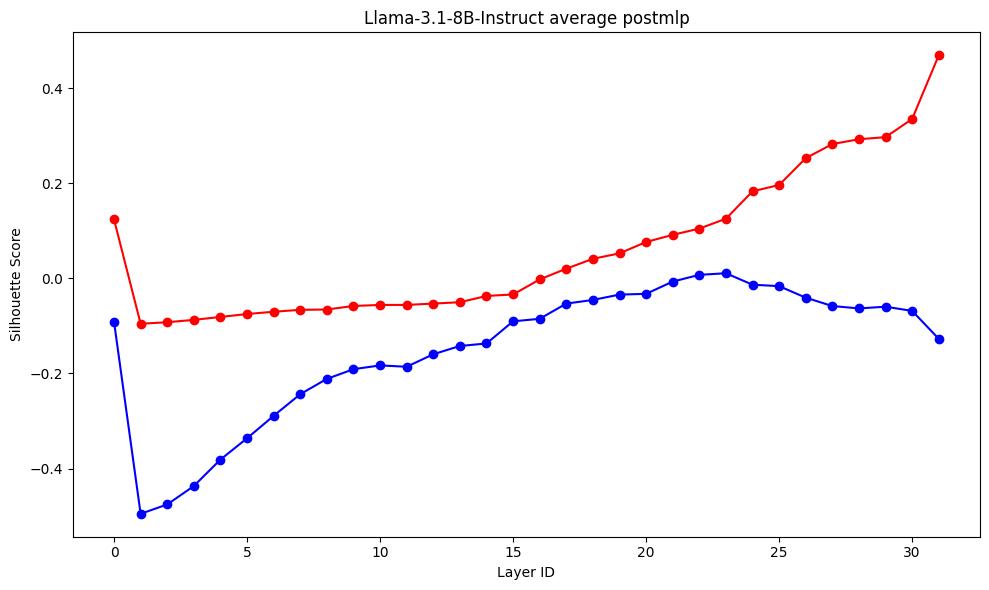} \\
        \addlinespace 
        
        Last Token & 
        Post Layer Output & 
        \includegraphics[width=0.16\linewidth]{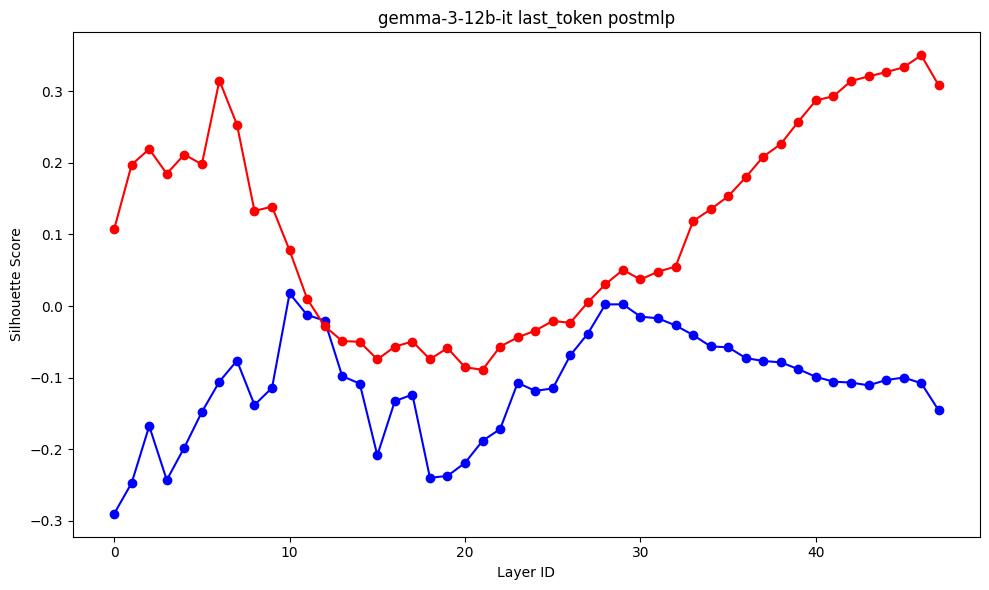} & 
        \includegraphics[width=0.16\linewidth]{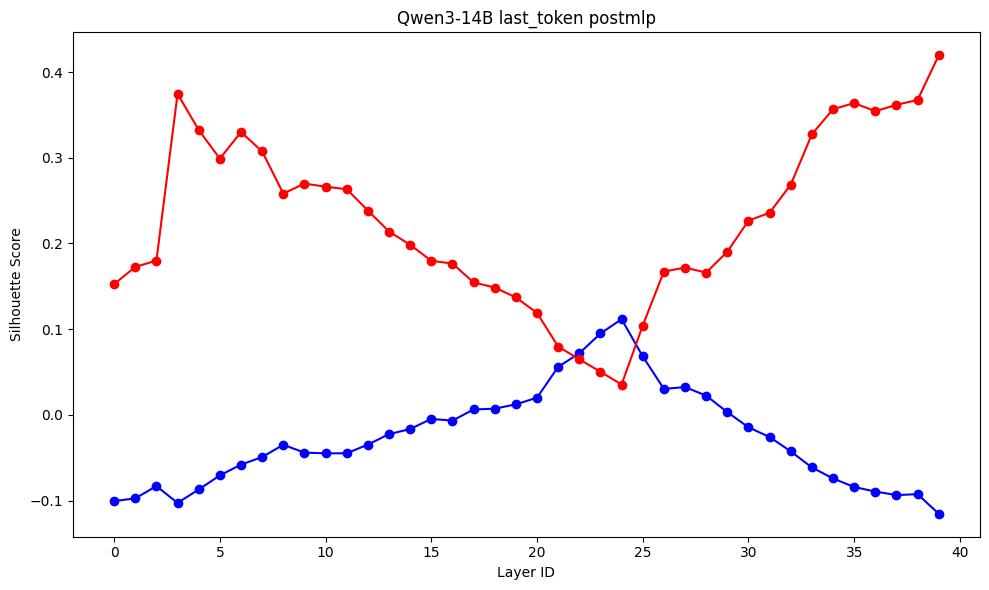} & 
        \includegraphics[width=0.16\linewidth]{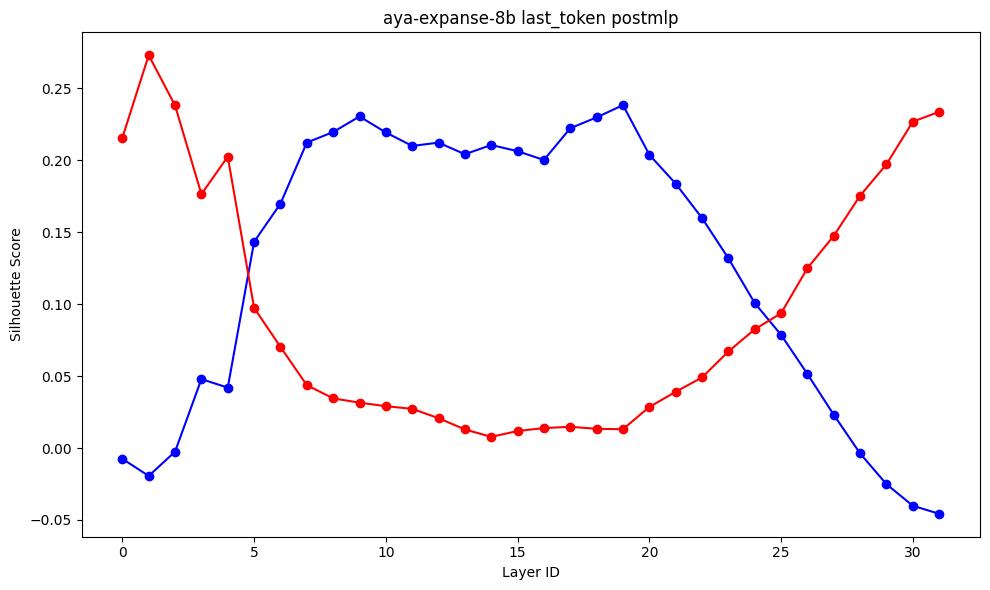} & 
        \includegraphics[width=0.16\linewidth]{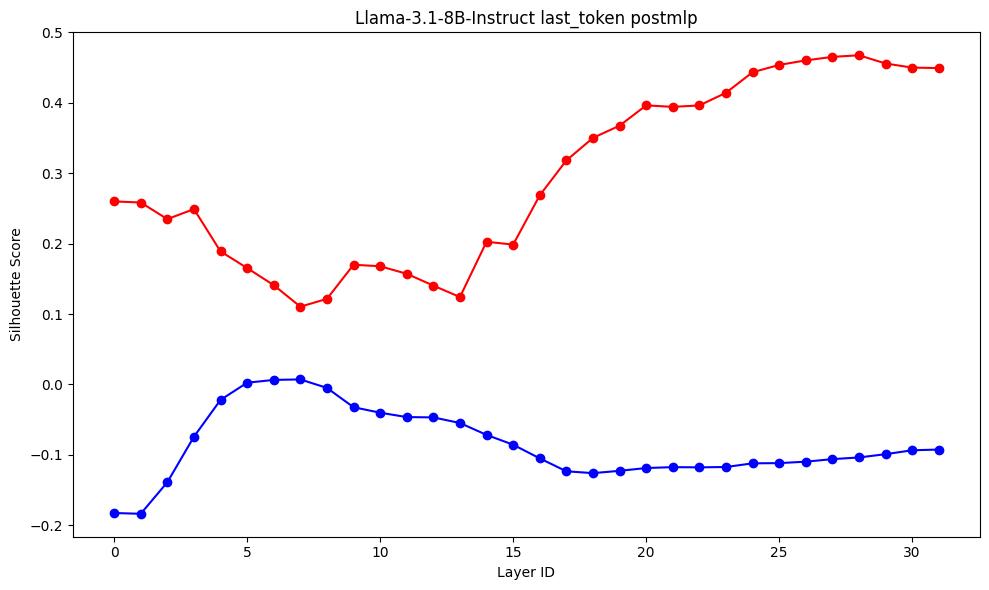} \\
        \addlinespace
    
        \bottomrule
    \end{tabular}
\end{table}

Prior to conducting large-scale extraction, we evaluated two extraction approaches based on the aggregation strategy (mean pooling across all tokens vs. last-token representation). We conducted these evaluations using the FLORES+ dataset, focusing specifically on English, Simplified Chinese, Indonesian, French, German, Spanish, Modern Standard Arabic (MSA), and Russian. For the models, we used one representative from each model family: Gemma 3 12B Instruct, Qwen 3 14B, Aya Expanse 8B, and Llama 3.1 8B Instruct.

To assess the quality of the representation space, we employed the Silhouette score, which measures cluster cohesion and separation on a scale of $[-1, 1]$, where $1$ indicates perfectly separated clusters, $0$ indicates overlapping clusters, and $-1$ indicates incorrect clustering. This metric enables us to quantify the distinctness of both language and semantic clusters.

Based on the results in Table 1, we selected the last-token representation for all subsequent large-scale analysis, as this configuration offers several distinct advantages. First, it reveals a consistent functional stratification across all model families (Gemma, Qwen, Aya, Llama): language clusters follow a U-shaped trend with higher cohesion in early and late layers, while semantic clusters exhibit an inverted U-shape, peaking in the middle layers. This aligns with the hypothesis that Transformer models handle surface-level syntactic processing in outer layers while concentrating abstract semantic reasoning in the middle layers \citep{tang-language-specific-neurons}.

\section{Experimental Procedure Details}
\label{appendix-procedure}
Our analysis follows up a four-stage hierarchical workflow to disentangled the drivers of multilingual representation:

\begin{enumerate}
    \item Representation Selection and Layer Analysis: Following our "Six Point Extraction Protocol," we first extract activations from the final token of each sequences. Then, we compute the Silhoutte Scores and LAPE values across all layers. Based on this metrics, we segment each model's depth into Language Dependent and Language Independent zones.
    \item Linguistic Factor Correlation: Rather than attributing layer behavior to a single dominant feature, we quantiy the relative influence of specific linguistic variables to explain the variance in Silhoutte Scores and LAPE values across layers. We systematically evaluate the influence of:
    \begin{itemize}
        \item Script: Evaluating whether languages cluster primarily due to shared writing systems (e.g., Latin, Cyrillic, Arabic).
        \item Resource Availability (Joshi Class) \cite{adelani-etal-2024-sib}: Assesing whether high-resource languages exhibit different merging dynamics compared to low-resource languages.
        \item Syntax: Correlating activations with typological word orders (e.g., VSO vs. SVO).
        \item Phonetics: Measuring sound patterns on layer separability.
    \end{itemize}
    \item Model Property Comparison: To explain the variation in layer behavior across models, we perform a cross-model comparative analysis based on architectural properties. We specifically examine the impact of:

    
    \begin{itemize}
        \item Token-based Script Clustering: We investigate if language groupings result from tokenizer artifacts rather than genuine linguistic similarity.
        \item Tokenizer Fertility: Comparing high-fertility languages against low-fertility ones to see how tokenization granularity affects representation merging.
        \item Normalization Position: Contrasting Pre-LN against Peri-LN to see if normalization placement affect the drift of language clusters.
        \item Sparsity (MoE vs. Dense): Analyzing how Mixture-of-Experts architectures influence multilingual representation dynamics compared to dense models.
    \end{itemize}
    \item Language Grouping Analysis: In cases where architectural properties do not fully explain layer behavior, we conduct a detailed examination of emergent language clusters. We systematically investigate whether the model's internal clusters align with established linguistic taxonomies by analyzing representational similarity at four distinct hierarchical levels:
    \begin{itemize}
        \item Regions: Grouping languages by geographical origin.
        \item Family: Assessing broad genealogical clusters.
        \item Sub-family and sub-sub-family: Drilling down into fine-grained lineages to determine if the model can distinguish between closely related linguistic sub-groups.
    \end{itemize}
\end{enumerate}

\newpage
\section{Best Extraction Point}
\label{appendix-best-extraction-point}
\begin{figure}[H]
    \centering
    \includegraphics[width=0.90\linewidth]{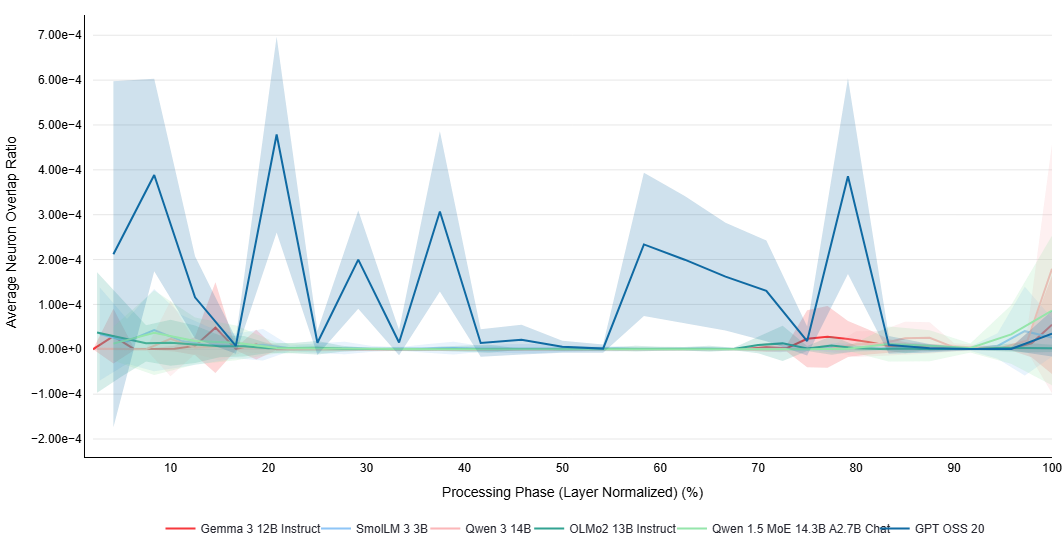}
    \caption{Average Neuron Overlap Ratio across all language pairs for all LLMs (including both Dense and MoE) in MLP Output extraction point.}
    \label{fig:ext-point-lape-mlp}
\end{figure}

Figure~\ref{fig:ext-point-lape-mlp} shows the Average Neuron Overlap Ratio across all language pairs for all LLMs in MLP Output extraction point.

\section{Language Family}
\label{appendix-language-family}
For the 79 languages analyzed, we source language family information from SIB-200 \citep{adelani-etal-2024-sib}. We make several adjustments on the family and subfamily details to better reflect linguistic relationships among the languages.
\begin{longtable}{
    p{2.5cm}  
    p{1.5cm}  
    c         
    p{2.4cm}  
    p{2.3cm}  
    p{2.3cm}  
    p{1.5cm}  
}
\caption{Language Family List} \\

\toprule
\textbf{Language} & \textbf{Code} & \textbf{Joshi Class} & \textbf{Family} & \textbf{Sub-family} & \textbf{Sub-sub-family} & \textbf{Region} \\
\midrule
\endfirsthead

\multicolumn{7}{c}{{\bfseries \tablename\ \thetable{} -- continued from previous page}} \\
\toprule
\textbf{Language} & \textbf{Code} & \textbf{Joshi Class} & \textbf{Family} & \textbf{Sub-family} & \textbf{Sub-sub-family} & \textbf{Region} \\
\midrule
\endhead

\midrule
\multicolumn{7}{r}{{Continued on next page...}} \\
\endfoot

\bottomrule
\endlastfoot

Vietnamese & vie\_Latn & 4 & Austroasiatic & Vietic & & Asia 3 \\
Somali & som\_Latn & 1 & Afro-Asiatic & Cushitic & & Africa \\
Yoruba & yor\_Latn & -1 & Atlantic-Congo & non-Bantu & & Africa \\
Cebuano & ceb\_Latn & 3 & Austronesian & Malayo-Polynesian & Greater Central Phillipine & Asia 3 \\
Ilocano & ilo\_Latn & 1 & Austronesian & Malayo-Polynesian & Northern Luzon & Asia 3 \\
Indonesian & ind\_Latn & 3 & Austronesian & Malayo-Polynesian & Malayic & Asia 3 \\
Javanese & jav\_Latn & 1 & Austronesian & Malayo-Polynesian & Javanesic & Asia 3 \\
Swahili & swh\_Latn & 2 & Atlantic-Congo & Bantu & Northeastern Bantu & Africa \\
Maori & mri\_Latn & 1 & Austronesian & Malayo-Polynesian & Oceanic & Oceania \\
South Azerbaijani & azb\_Arab & 1 & Turkic & Oghuz & Central Oghuz & Asia 1 \\

Southern Pashto & pbt\_Arab & 1 & Indo-European & Indo-Iranian & Iranian & Asia 1 \\
MSA (Arabic) & arb\_Arab & 5 & Afro-Asiatic & Semitic & Standard Arabic & Asia 1 \\
Turkish & tur\_Latn & 4 & Turkic & Oghuz & West Oghuz & Asia 1 \\
Finnish & fin\_Latn & 4 & Uralic & & & Europe 1 \\
Bengali & ben\_Beng & 3 & Indo-European & Indo-Iranian & Indo-Aryan & Asia 2 \\
Japanese & jpn\_Jpan & 5 & Japonic & & & Asia 3 \\
Korean & kor\_Hang & 4 & Koreanic & & & Asia 3 \\
Northern Kurdish & kmr\_Latn & 1 & Indo-European & Indo-Iranian & Iranian & Asia 1 \\
Lithuanian & lit\_Latn & 3 & Indo-European & Balto-Slavic & Baltic & Europe 1 \\
Hungarian & hun\_Latn & 4 & Uralic & & & Europe 1 \\

Dutch & nld\_Latn & 4 & Indo-European & Germanic & West Germanic & Europe 1 \\
Swedish & swe\_Latn & 4 & Indo-European & Germanic & North Germanic & Europe 1 \\
German & deu\_Latn & 5 & Indo-European & Germanic & West Germanic & Europe 1 \\
French & fra\_Latn & 5 & Indo-European & Romance & & Europe 1 \\
Italian & ita\_Latn & 4 & Indo-European & Romance & & Europe 1 \\
Portuguese & por\_Latn & 4 & Indo-European & Romance & & Europe 1 \\
Spanish & spa\_Latn & 5 & Indo-European & Romance & & Europe 1 \\
Romanian & ron\_Latn & 3 & Indo-European & Romance & & Europe 2 \\
Polish & pol\_Latn & 4 & Indo-European & Balto-Slavic & West Slavic & Europe 2 \\
Slovak & slk\_Latn & 3 & Indo-European & Balto-Slavic & West Slavic & Europe 2 \\

Serbian & srp\_Cyrl & 4 & Indo-European & Balto-Slavic & South Slavic & Europe 2 \\
Czech & ces\_Latn & 4 & Indo-European & Balto-Slavic & West Slavic & Europe 1 \\
Kannada & kan\_Knda & 1 & Dravidian & South Dravidian & Tamil-Kannada & Asia 2 \\
Tamil & tam\_Taml & 3 & Dravidian & South Dravidian & Tamil-Kannada & Asia 2 \\
Telugu & tel\_Telu & 1 & Dravidian & South Dravidian & Teluguic & Asia 2 \\
Hindi & hin\_Deva & 4 & Indo-European & Indo-Iranian & Indo-Aryan & Asia 2 \\
Marathi & mar\_Deva & 2 & Indo-European & Indo-Iranian & Indo-Aryan & Asia 2 \\
Khmer & khm\_Khmr & 1 & Austroasiatic & Khmeric & & Asia 3 \\
Lao & lao\_Laoo & 2 & Tai-Kadai & Lao-Thai & & Asia 3 \\
Thai & tha\_Thai & 3 & Tai-Kadai & Lao-Thai & & Asia 3 \\

Xhosa & xho\_Latn & 2 & Atlantic-Congo & Bantu & Southern Bantu & Africa \\
Zulu & zul\_Latn & 2 & Atlantic-Congo & Bantu & Southern Bantu & Africa \\
Amharic & amh\_Ethi & 2 & Afro-Asiatic & Semitic & Amharic-Argobba & Africa \\ 
Western Persian & pes\_Arab & 4 & Indo-European & Indo-Iranian & Iranian & Asia 1 \\
Hebrew & heb\_Hebr & 3 & Afro-Asiatic & Semitic & Hebrewic & Asia 1 \\
Standard Moroccan Tamazight & zgh\_Tfng & -1 & Afro-Asiatic & Berber & & Africa \\
Tamasheq (Tifinagh) & taq\_Tfng & -1 & Afro-Asiatic & Berber & & Africa \\
Central Aymara & ayr\_Latn & 1 & Aymaran & & & Americas \\
Ayacucho Quechua & quy\_Latn & 1 & Quechuan & & & Americas \\
Tamasheq (Latin) & taq\_Latn & -1 & Afro-Asiatic & Berber & & Africa \\

North Azerbaijani & azj\_Latn & 1 & Turkic & Oghuz & Central Oghuz & Asia 1 \\
Icelandic & isl\_Latn & 2 & Indo-European & Germanic & North Germanic & Europe 1 \\
West Central Oromo & gaz\_Latn & 1 & Afro-Asiatic & Cushitic & & Africa \\
Standard Latvian & lvs\_Latn & 3 & Indo-European & Balto-Slavic & Baltic & Europe 2 \\
Northern Estonian & ekk\_Latn & -1 & Uralic & & & Europe 1 \\
Paraguayan Guaraní & gug\_Latn & -1 & Tupian & & & Americas \\
Banjar (Latin script) & bjn\_Latn & 1 & Austronesian & Malayo-Polynesian & Malayic & Asia 3 \\
Bulgarian & bul\_Cyrl & 3 & Indo-European & Balto-Slavic & South Slavic & Europe 2 \\
Russian & rus\_Cyrl & 4 & Indo-European & Balto-Slavic & East Slavic & Europe 2 \\
Ukrainian & ukr\_Cyrl & 3 & Indo-European & Balto-Slavic & East Slavic & Europe 2 \\

Minangkabau (Latin) & min\_Latn & 1 & Austronesian & Malayo-Polynesian & Malayic & Asia 3 \\
Sundanese & sun\_Latn & 1 & Austronesian & Malayo-Polynesian & Sundanese & Asia 3 \\
Filipino & fil\_Latn & -1 & Austronesian & Malayo-Polynesian & Greater Central Phillipine & Asia 3 \\
Waray & war\_Latn & 1 & Austronesian & Malayo-Polynesian & Greater Central Phillipine & Asia 3 \\
Standard Malay & zsm\_Latn & 3 & Austronesian & Malayo-Polynesian & Malayic & Asia 3 \\
English & eng\_Latn & 5 & Indo-European & Germanic & West Germanic & Europe 1 \\
Urdu & urd\_Arab & 3 & Indo-European & Indo-Iranian & Indo-Aryan & Asia 2 \\
Banjar (Arabic script) & bjn\_Arab & 1 & Austronesian & Malayo-Polynesian & Malayic & Asia 3 \\
Armenian & hye\_Armn & 1 & Indo-European & Armenian & & Asia 1 \\
Minangkabau (Arabic) & min\_Arab & 1 & Austronesian & Malayo-Polynesian & Malayic & Asia 3 \\

Norwegian Bokmål & nob\_Latn & 1 & Indo-European & Germanic & North Germanic & Europe 1 \\
Igbo & ibo\_Latn & -1 & Atlantic-Congo & non-Bantu & & Africa \\
Hausa & hau\_Latn & 2 & Afro-Asiatic & Chadic & & Africa \\
Yue Chinese & yue\_Hant & -1 & Sino-Tibetan & Sinitic & & Asia 3 \\
Wu Chinese & wuu\_Hans & -1 & Sino-Tibetan & Sinitic & & Asia 3 \\
Mandarin Chinese (Standard Beijing) & cmn\_Hans & -1 & Sino-Tibetan & Sinitic & & Asia 3 \\
Mandarin Chinese (Taiwanese) & cmn\_Hant & -1 & Sino-Tibetan & Sinitic & & Asia 3 \\
Fijian & fij\_Latn & 1 & Austronesian & Malayo-Polynesian & Oceanic & Oceania \\
Samoan & smo\_Latn & 1 & Austronesian & Malayo-Polynesian & Oceanic & Oceania \\

\end{longtable}

\newpage
\section{Language Properties}
\label{appendix-language-properties}
For clustering purposes, we characterize each language based on the Syntax, Phonetics, and Tokenization.

\begin{longtable}{
    p{2.7cm}  
    p{1cm}  
    p{1.8cm}  
    p{1.3cm} 
    p{1.3cm} 
    p{1.3cm} 
    p{1.3cm} 
    p{1.3cm}  
    p{1.3cm}
}
\caption{Language Properties List} \\

\toprule
\textbf{Language} & \textbf{Syntax} & \textbf{Phonetics} & \textbf{Token SmolLM3 3B} & \textbf{Token Qwen3 14B} & \textbf{Token Gemma 3 12B IT} & \textbf{Token GPT OSS 20B} & \textbf{Token OLMo 2 1124 13B Instruct} & \textbf{Token Qwen1.5 MoE A2.7B Chat}\\
\midrule
\endfirsthead

\multicolumn{9}{c}{{\bfseries \tablename\ \thetable{} -- continued from previous page}} \\
\toprule
\textbf{Language} & \textbf{Syntax} & \textbf{Phonetics} & \textbf{Token SmolLM3 3B} & \textbf{Token Qwen3 14B} & \textbf{Token Gemma 3 12B IT} & \textbf{Token GPT OSS 20B} & \textbf{Token OLMo 2 1124 13B Instruct} & \textbf{Token Qwen1.5 MoE A2.7B Chat}\\
\midrule
\endhead

\midrule
\multicolumn{9}{r}{{Continued on next page...}} \\
\endfoot

\bottomrule
\endlastfoot

Vietnamese & SVO & Afro-Asia A & Latn\_19 & Latn\_19 & Latn\_10 & Latn\_10 & Latn\_13 & Latn\_19 \\
Somali & SOV & Afro-Asia A & Latn\_15 & Latn\_15 & Latn\_3 & Latn\_11 & Latn\_18 & Latn\_15 \\
Yoruba & SVO & Afro-Asia A & Latn\_10 & Latn\_10 & Latn\_17 & Latn\_17 & Latn\_12 & Latn\_10 \\
Cebuano & VSO & Afro-Asia B & Latn\_14 & Latn\_11 & Latn\_7 & Latn\_7 & Latn\_17 & Latn\_11 \\
Ilocano & VSO & Afro-Asia B & Latn\_14 & Latn\_11 & Latn\_7 & Latn\_7 & Latn\_17 & Latn\_11 \\
Indonesian & SVO & Afro-Asia B & Latn\_14 & Latn\_11 & Latn\_7 & Latn\_7 & Latn\_17 & Latn\_11 \\
Javanese & SVO & Afro-Asia B & Latn\_14 & Latn\_11 & Latn\_7 & Latn\_7 & Latn\_17 & Latn\_11 \\
Swahili & SVO & Afro-Asia B & Latn\_13 & Latn\_12 & Latn\_8 & Latn\_8 & Latn\_16 & Latn\_12 \\
Maori & VSO & Afro-Asia B & Latn\_13 & Latn\_12 & Latn\_9 & Latn\_9 & Latn\_16 & Latn\_12 \\
South Azerbaijani & SOV & Arab Roots & Arab\_3 & Arab\_2 & Arab\_1 & Arab\_1 & Arab\_2 & Arab\_2 \\

Southern Pashto & SOV & Arab Roots & Arab\_2 & Arab\_2 & Arab\_2 & Arab\_2 & Arab\_2 & Arab\_2 \\
MSA (Arabic) & VSO & Arab Roots & Arab\_4 & Arab\_3 & Arab\_5 & Arab\_5 & Arab\_3 & Arab\_3 \\
Turkish & SOV & Eurasia & Latn\_16 & Latn\_16 & Latn\_4 & Latn\_14 & Latn\_10 & Latn\_16 \\
Finnish & SVO & Eurasia & Latn\_1 & Latn\_1 & Latn\_16 & Latn\_5 & Latn\_1 & Latn\_1 \\
Bengali & SOV & Eurasia & Beng & Beng & Beng & Beng & Beng & Beng \\
Japanese & SOV & Eurasia & Jpan & Jpan & Jpan & Jpan & Jpan & Jpan \\
Korean & SOV & Eurasia & Hang & Hang & Hang & Hang & Hang & Hang \\
Northern Kurdish & SOV & European A & Latn\_17 & Latn\_17 & Latn\_5 & Latn\_15 & Latn\_11 & Latn\_17 \\
Lithuanian & SVO & European A & Latn\_2 & Latn\_2 & Latn\_19 & Latn\_2 & Latn\_2 & Latn\_2 \\
Hungarian & SVO & European A & Latn\_4 & Latn\_4 & Latn\_15 & Latn\_4 & Latn\_4 & Latn\_4 \\

Dutch & SVO & European A & Latn\_5 & Latn\_5 & Latn\_6 & Latn\_7 & Latn\_5 & Latn\_5 \\
Swedish & SVO & European A & Latn\_5 & Latn\_5 & Latn\_6 & Latn\_7 & Latn\_5 & Latn\_5 \\
German & SVO & European A & Latn\_6 & Latn\_6 & Latn\_6 & Latn\_7 & Latn\_6 & Latn\_6 \\
French & SVO & European B & Latn\_8 & Latn\_8 & Latn\_6 & Latn\_6 & Latn\_7 & Latn\_8 \\
Italian & SVO & European B & Latn\_8 & Latn\_8 & Latn\_6 & Latn\_6 & Latn\_7 & Latn\_8 \\
Portuguese & SVO & European B & Latn\_8 & Latn\_8 & Latn\_6 & Latn\_6 & Latn\_7 & Latn\_8 \\
Spanish & SVO & European B & Latn\_8 & Latn\_8 & Latn\_6 & Latn\_6 & Latn\_7 & Latn\_8 \\
Romanian & SVO & European B & Latn\_8 & Latn\_8 & Latn\_6 & Latn\_6 & Latn\_7 & Latn\_8 \\
Polish & SVO & European C & Latn\_3 & Latn\_3 & Latn\_14 & Latn\_3 & Latn\_3 & Latn\_3 \\
Slovak & SVO & European C & Latn\_3 & Latn\_3 & Latn\_14 & Latn\_3 & Latn\_3 & Latn\_3 \\

Serbian & SVO & European C & Cyrl\_1 & Cyrl\_1 & Cyrl\_1 & Cyrl\_1 & Cyrl\_1 & Cyrl\_1 \\
Czech & SVO & Indian & Latn\_3 & Latn\_3 & Latn\_14 & Latn\_3 & Latn\_3 & Latn\_3 \\
Kannada & SOV & Indian & Knda & Knda & Knda & Knda & Knda & Knda \\
Tamil & SOV & Indian & Taml & Taml & Taml & Taml & Taml & Taml \\
Telugu & SOV & Indian & Telu & Telu & Telu & Telu & Telu & Telu \\
Hindi & SOV & Indian & Deva & Deva & Deva & Deva & Deva & Deva \\
Marathi & SOV & Indian & Deva & Deva & Deva & Deva & Deva & Deva \\
Khmer & SVO & Mekong Roots & Khmr & Khmr & Khmr & Khmr & Khmr & Khmr \\
Lao & SVO & Mekong Roots & Laoo & Laoo & Laoo & Laoo & Laoo & Laoo \\
Thai & SVO & Mekong Roots & Thai & Thai & Thai & Thai & Thai & Thai \\

Xhosa & SVO & Nguni & Latn\_18 & Latn\_18 & Latn\_1 & Latn\_1 & Latn\_19 & Latn\_18 \\
Zulu & SVO & Nguni & Latn\_18 & Latn\_18 & Latn\_1 & Latn\_1 & Latn\_19 & Latn\_18 \\
Amharic & SOV & Unclassified & Ethi & Ethi & Ethi & Ethi & Ethi & Ethi \\
Western Persian & SOV & Unclassified & Arab\_3 & Arab\_2 & Arab\_1 & Arab\_1 & Arab\_2 & Arab\_2 \\
Hebrew & SVO & Unclassified & Hebr & Hebr & Hebr & Hebr & Hebr & Hebr \\
Standard Moroccan Tamazight & VSO & Unclassified & Tfng & Tfng & Tfng & Tfng & Tfng & Tfng \\
Tamasheq (Tifinagh) & VSO & Unclassified & Tfng & Tfng & Tfng & Tfng & Tfng & Tfng \\
Central Aymara & SOV & Unclassified & Latn\_12 & Latn\_13 & Latn\_12 & Latn\_12 & Latn\_15 & Latn\_13 \\
Ayacucho Quechua & SOV & Unclassified & Latn\_12 & Latn\_13 & Latn\_12 & Latn\_12 & Latn\_15 & Latn\_13 \\
Tamasheq (Latin) & VSO & Unclassified & Latn\_11 & Latn\_14 & Latn\_11 & Latn\_13 & Latn\_14 & Latn\_14 \\

North Azerbaijani & SOV & Unclassified & Latn\_16 & Latn\_16 & Latn\_4 & Latn\_14 & Latn\_10 & Latn\_16 \\
Icelandic & SVO & Unclassified & Latn\_7 & Latn\_7 & Latn\_18 & Latn\_16 & Latn\_9 & Latn\_7 \\
West Central Oromo & SOV & Unclassified & Latn\_15 & Latn\_15 & Latn\_2 & Latn\_18 & Latn\_18 & Latn\_15 \\
Standard Latvian & SVO & Unclassified & Latn\_2 & Latn\_2 & Latn\_19 & Latn\_2 & Latn\_2 & Latn\_2 \\
Northern Estonian & SVO & Unclassified & Latn\_1 & Latn\_1 & Latn\_16 & Latn\_5 & Latn\_1 & Latn\_1 \\
Paraguayan Guaraní & SVO & Unclassified & Latn\_9 & Latn\_9 & Latn\_13 & Latn\_6 & Latn\_8 & Latn\_9 \\
Banjar (Latin script) & SVO & Unclassified & Latn\_14 & Latn\_11 & Latn\_7 & Latn\_7 & Latn\_17 & Latn\_11 \\
Bulgarian & SVO & Unclassified & Cyrl\_1 & Cyrl\_1 & Cyrl\_1 & Cyrl\_1 & Cyrl\_1 & Cyrl\_1 \\
Russian & SVO & Unclassified & Cyrl\_2 & Cyrl\_2 & Cyrl\_2 & Cyrl\_2 & Cyrl\_2 & Cyrl\_2 \\
Ukrainian & SVO & Unclassified & Cyrl\_2 & Cyrl\_2 & Cyrl\_2 & Cyrl\_2 & Cyrl\_2 & Cyrl\_2 \\

Minangkabau (Latin) & SVO & Unclassified & Latn\_14 & Latn\_11 & Latn\_7 & Latn\_7 & Latn\_17 & Latn\_11 \\
Sundanese & SVO & Unclassified & Latn\_14 & Latn\_11 & Latn\_7 & Latn\_7 & Latn\_17 & Latn\_11 \\
Filipino & VSO & Unclassified & Latn\_14 & Latn\_11 & Latn\_7 & Latn\_7 & Latn\_17 & Latn\_11 \\
Waray & VSO & Unclassified & Latn\_14 & Latn\_11 & Latn\_7 & Latn\_7 & Latn\_17 & Latn\_11 \\
Standard Malay & SVO & Unclassified & Latn\_14 & Latn\_11 & Latn\_7 & Latn\_7 & Latn\_17 & Latn\_11 \\
English & SVO & Unclassified & Latn\_14 & Latn\_11 & Latn\_6 & Latn\_7 & Latn\_5 & Latn\_11 \\
Urdu & SOV & Unclassified & Arab\_2 & Arab\_2 & Arab\_3 & Arab\_3 & Arab\_2 & Arab\_2 \\
Banjar (Arabic script) & SVO & Unclassified & Arab\_1 & Arab\_1 & Arab\_4 & Arab\_4 & Arab\_1 & Arab\_1 \\
Armenian & SOV & Unclassified & Armn & Armn & Armn & Armn & Armn & Armn \\
Minangkabau (Arabic) & SVO & Unclassified & Arab\_1 & Arab\_1 & Arab\_4 & Arab\_4 & Arab\_1 & Arab\_1 \\

Norwegian Bokmål & SVO & Unclassified & Latn\_5 & Latn\_5 & Latn\_6 & Latn\_7 & Latn\_5 & Latn\_5 \\
Igbo & SVO & Unclassified & Latn\_10 & Latn\_10 & Latn\_17 & Latn\_8 & Latn\_12 & Latn\_10 \\
Hausa & SVO & Unclassified & Latn\_13 & Latn\_12 & Latn\_8 & Latn\_8 & Latn\_16 & Latn\_12 \\
Yue Chinese & SVO & Unclassified & Hant & Hant & Hant & Hant & Hant & Hant \\
Wu Chinese & SVO & Unclassified & Hans & Hans & Hans & Hans & Hans & Hans \\
Mandarin Chinese (Beijing) & SVO & Unclassified & Hans & Hans & Hans & Hans & Hans & Hans \\
Mandarin Chinese (Taiwan) & SVO & Unclassified & Hant & Hant & Hant & Hant & Hant & Hant \\
Fijian & VSO & Unclassified & Latn\_13 & Latn\_12 & Latn\_9 & Latn\_9 & Latn\_16 & Latn\_12 \\
Samoan & VSO & Unclassified & Latn\_13 & Latn\_12 & Latn\_9 & Latn\_9 & Latn\_16 & Latn\_12 \\

\end{longtable}

\newpage
\section{Extraction Point Selection}
\label{appendix-ext-point-selection}
\begin{figure*}[ht]
    \centering

    \subfigure[gpt-oss-20b]{
        \includegraphics[width=0.48\textwidth]{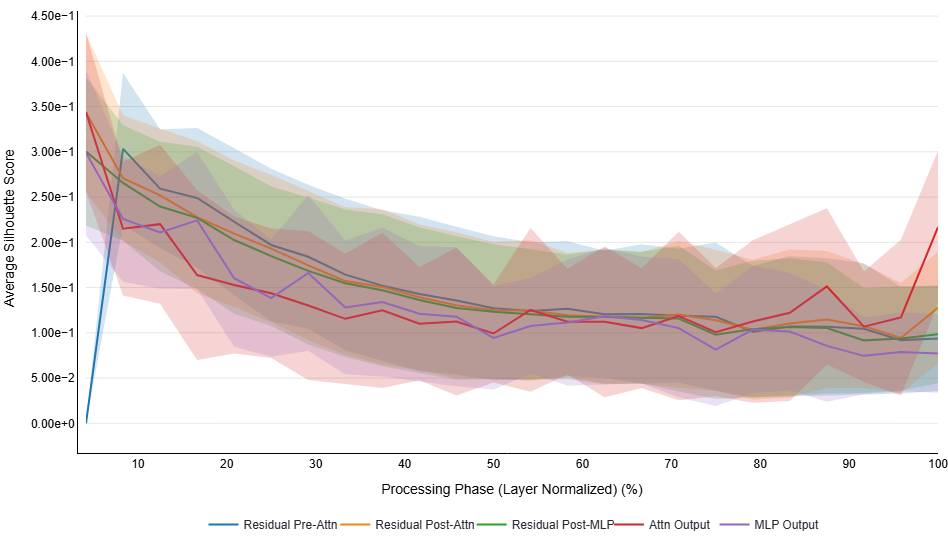}
        \label{fig:ext-point-comparison-silhouette-gpt}
    }
    \hfill
    \subfigure[OLMo-2-1124-13B-Instruct]{
        \includegraphics[width=0.48\textwidth]{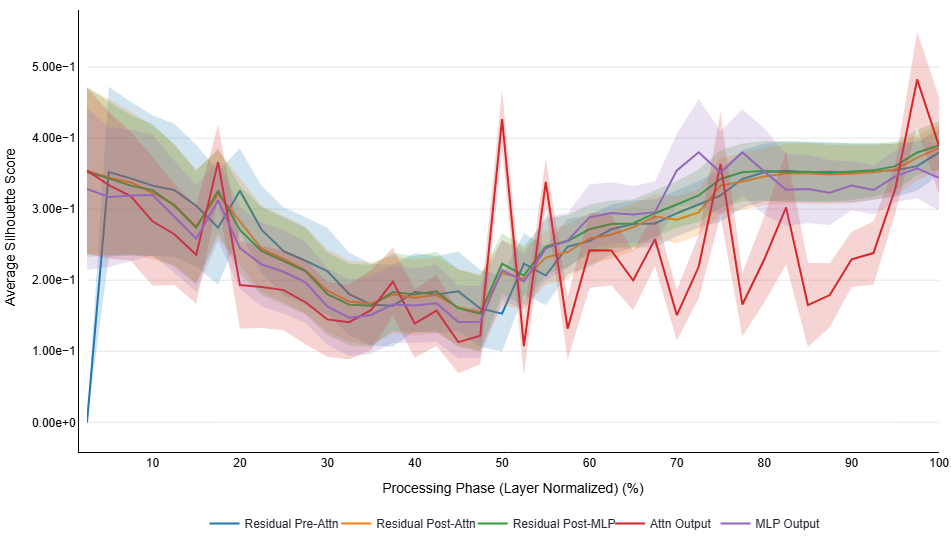}
        \label{fig:ext-point-comparison-silhouette-olmo2}
    }
    \hfill
    \subfigure[Qwen3-14B]{
        \includegraphics[width=0.48\textwidth]{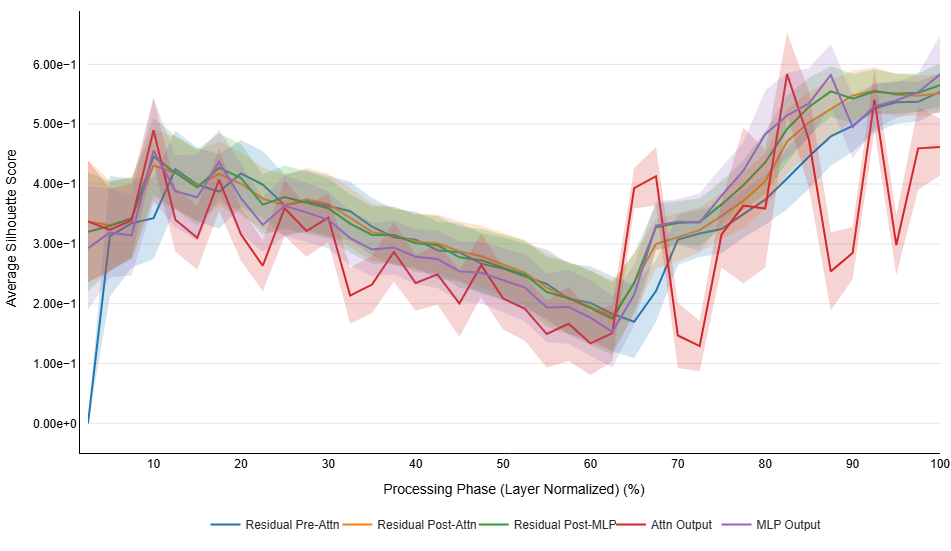}
        \label{fig:ext-point-comparison-silhouette-qwen3}
    }
    \hfill
    \subfigure[Qwen1.5-MoE-A2.7B-Chat]{
        \includegraphics[width=0.48\textwidth]{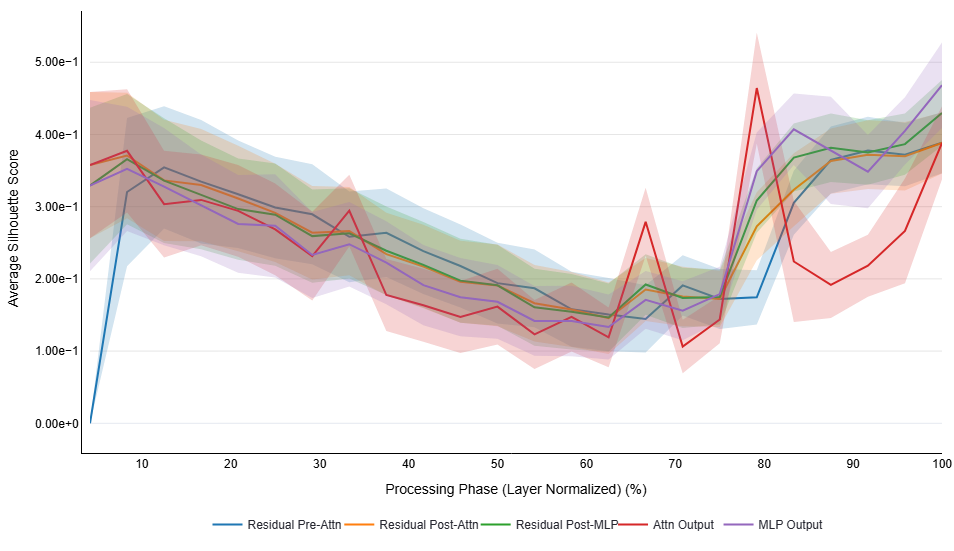}
        \label{fig:ext-point-comparison-silhouette-qwenmoe}
    }
    \hfill
    \subfigure[SmolLM3-3B]{
        \includegraphics[width=0.48\textwidth]{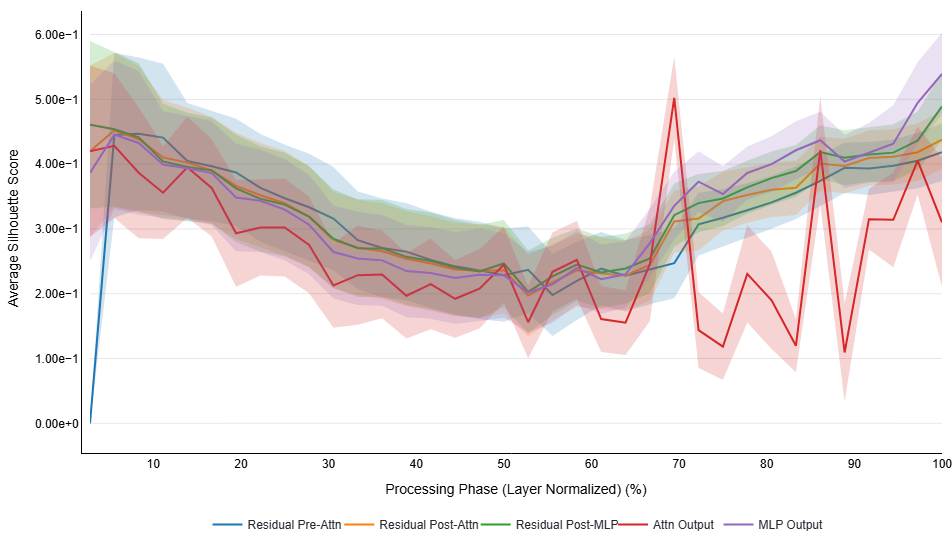}
        \label{fig:ext-point-comparison-silhouette-smol}
    }

    \caption{Full Results of Average Silhouette Score grouped by the extraction point of the activations.}
    \label{fig:appendix-ext-point-comparison}
\end{figure*}

\newpage
\section{Language Family Factors}
\label{appendix-family-factor-language}
\begin{figure}[H]
    \centering
    \subfigure[gpt-oss-20b]{
        \includegraphics[width=0.48\textwidth]{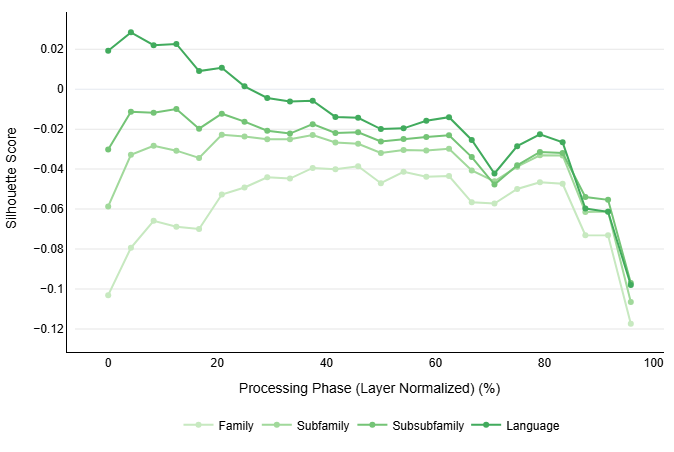}
        \label{fig:langfam-factor-silhouette-gpt}
    }
    \hfill
    \subfigure[OLMo-2-1124-13B-Instruct]{
        \includegraphics[width=0.48\textwidth]{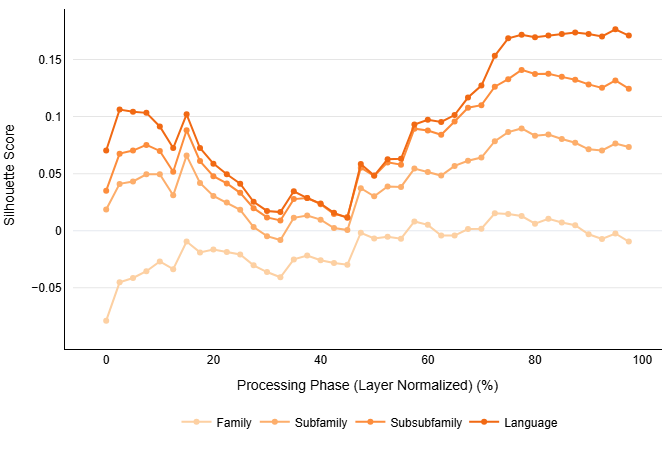}
        \label{fig:langfam-factor-silhouette-olmo2}
    }
    \hfill
    \subfigure[Qwen3-14B]{
        \includegraphics[width=0.48\textwidth]{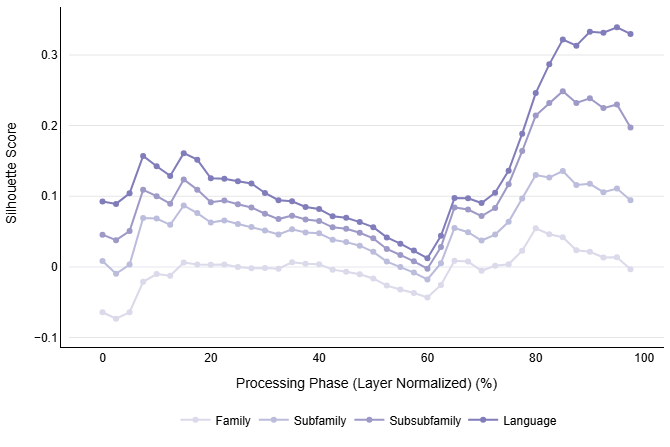}
        \label{fig:langfam-factor-silhouette-olmo2}
    }
    \hfill
    \subfigure[Qwen1.5-MoE-A2.7B-Chat]{
        \includegraphics[width=0.48\textwidth]{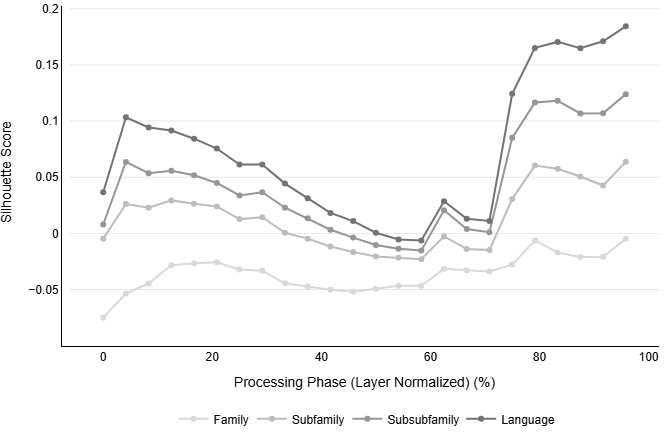}
        \label{fig:langfam-factor-silhouette-olmo2}
    }
    \hfill
    \subfigure[SmolLM3-3B]{
        \includegraphics[width=0.48\textwidth]{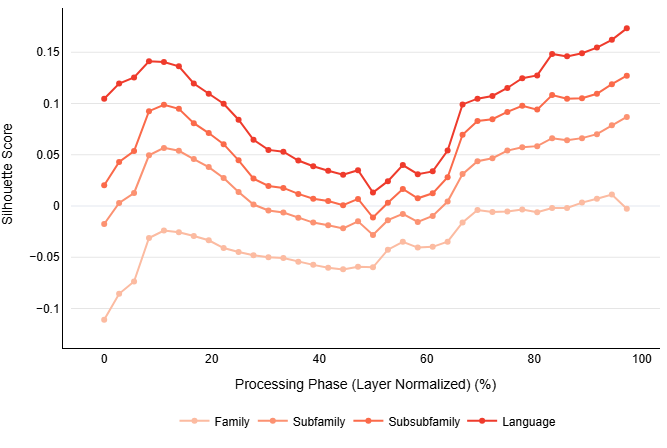}
        \label{fig:langfam-factor-silhouette-olmo2}
    }
    \caption{Full Results of Silhouette Score grouped by Language Family Levels.}
    \label{fig:appendix-lang-factors-comparison}
\end{figure}

\newpage
\section{Surface Property Factors}
\label{appendix-textual-property}
\begin{figure}[H]
    \centering

    \subfigure[gpt-oss-20b]{
        \includegraphics[width=0.48\textwidth]{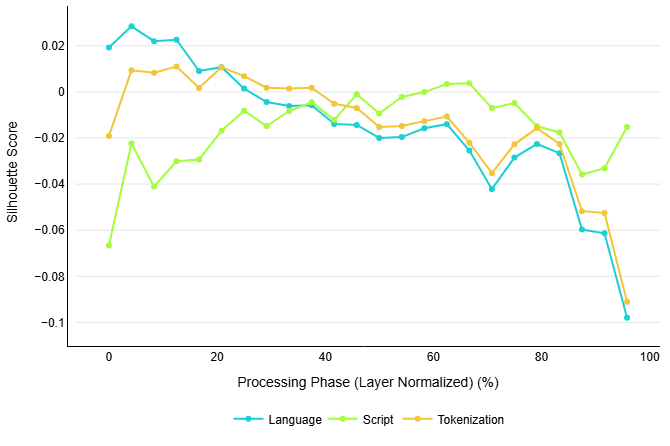}
        \label{fig:textual-factor-silhouette-gpt}
    }
    \hfill
    \subfigure[OLMo-2-1124-13B-Instruct]{
        \includegraphics[width=0.48\textwidth]{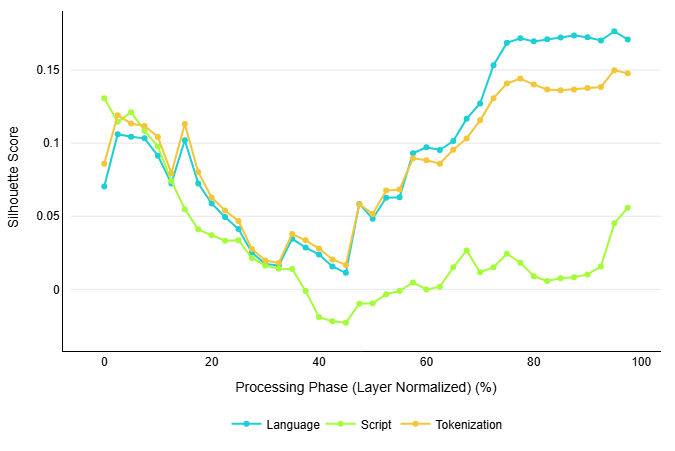}
        \label{fig:textual-factor-silhouette-olmo2}
    }
    \hfill
    \subfigure[Qwen3-14B]{
        \includegraphics[width=0.48\textwidth]{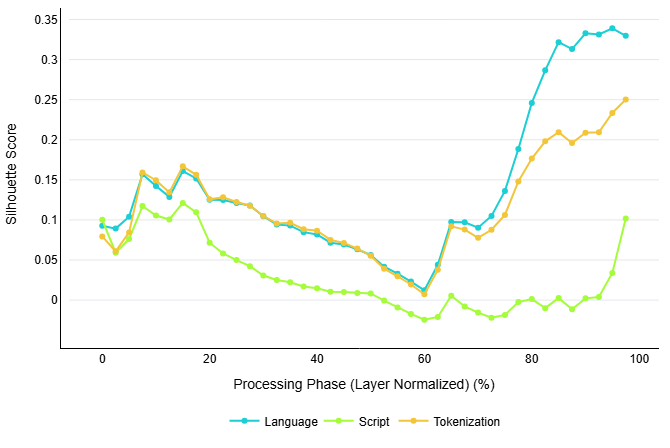}
        \label{fig:textual-factor-silhouette-qwen}
    }
    \hfill
    \subfigure[Qwen1.5-MoE-A2.7B-Chat]{
        \includegraphics[width=0.48\textwidth]{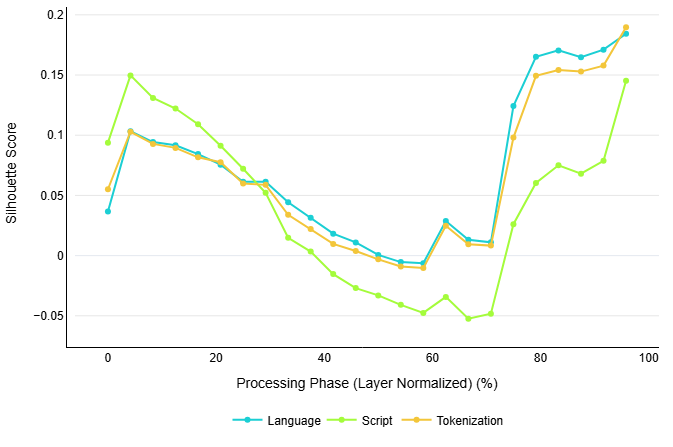}
        \label{fig:textual-factor-silhouette-qwenmoe}
    }
    \hfill
    \subfigure[gemma-3-12b-it]{
        \includegraphics[width=0.48\textwidth]{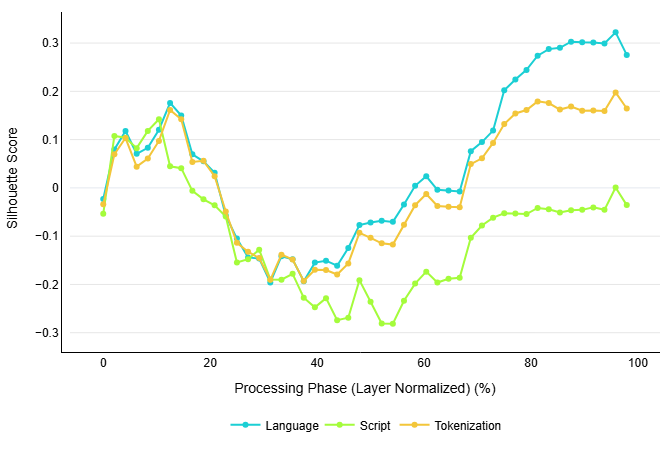}
        \label{fig:textual-factor-silhouette-gemma}
    }

    \caption{Full Results of Silhouette Score grouped by Language Family Levels.}
    \label{fig:appendix-textual-factors-comparison}
\end{figure}

\newpage
\section{Non-Surface Property Factors}
\label{appendix-non-textual-property}
\begin{figure}[H]
    \centering

    \subfigure[Syntax]{
        \includegraphics[width=0.31\textwidth]{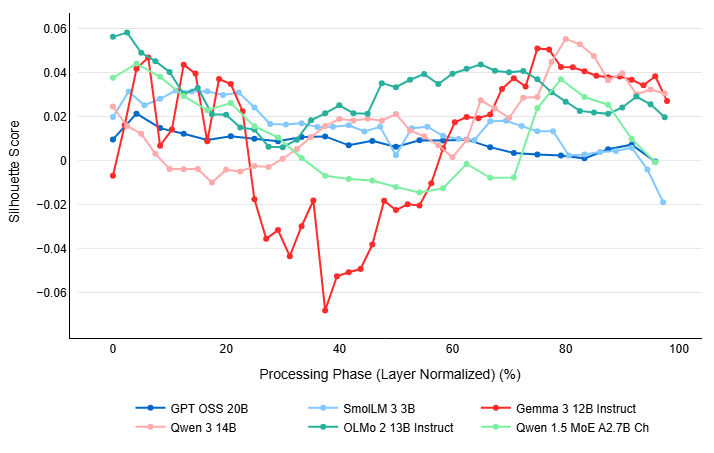}
        \label{fig:syntax-factor-silhouette}
    }
    \hfill
    \subfigure[Joshi's Class]{
        \includegraphics[width=0.31\textwidth]{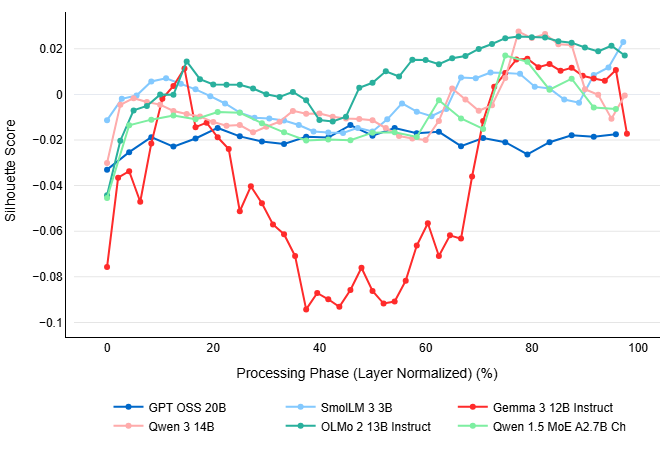}
        \label{fig:joshi-factor-silhouette}
    }
    \hfill
    \subfigure[Phonetics]{
        \includegraphics[width=0.31\textwidth]{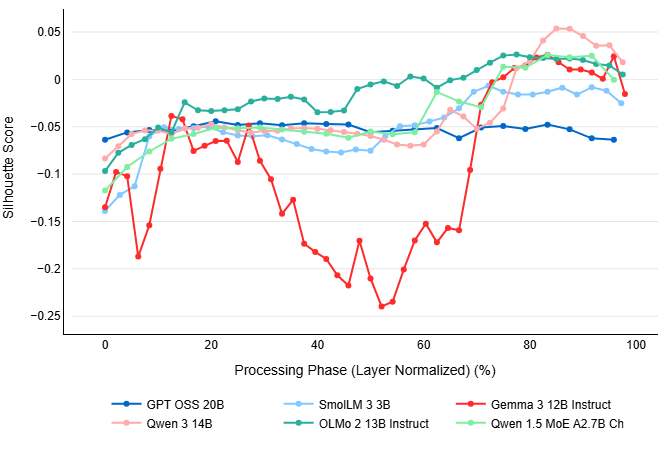}
        \label{fig:phonetics-factor-silhouette}
    }

    \caption{Non-Textual Property Effect on Representation Separability based on Language in Model X.}
    \label{fig:appendix-nontextual-factors-comparison}
\end{figure}

\section{Model Properties}
\label{appendix-model-properties}
\begin{table}[htbp]
\centering
\caption{Model Architecture}
\label{tab:models_arch}
\vspace{3mm}

\begin{tabular*}{\textwidth}{@{\extracolsep{\fill}} l l l l l l @{}}
\toprule
\textbf{Model Name} & \textbf{Layers} & \textbf{Total/Active Params} & \textbf{Dense/MoE} & \textbf{Norm. Strategy} & \textbf{Lang.} \\
\midrule
Gemma 3    & 48         & 12B/12B & Dense & Peri-LN & Multi (140+)  \\
Qwen 3               & 48  & 14B/14B  & Dense & Pre-LN & Multi (140+) \\
GPT-OSS & 24 & 21B/3.6B & MOE (32) & Pre-LN & Multi \\
SmolLM 3 & 36 & 3B/3B & Dense & Pre-LN & Multi (6+) \\
OLMo 2 & 40 & 13B/13B & Dense & QK-Norm + Out. Norm & Mono (12) \\
Qwen 1.5 Chat & 24 & 14.3B/2.7B & MOE (60) & Pre-LN & Multi (12+) \\
\bottomrule
\end{tabular*}
\end{table}

\begin{table}[htbp]
\centering
\caption{Attention Mechanisms, Tokenization, and Training Focus}
\label{tab:model_details}
\vspace{3mm}

\begin{tabular*}{\textwidth}{@{\extracolsep{\fill}} l l l l l l @{}}
\toprule
\textbf{Model} & \textbf{Attn. Mechanism} & \textbf{Ratio} & \textbf{Attn Sinks?} & \textbf{Tokenizer (Vocab)} & \textbf{Focus} \\
\midrule
Gemma 3 & Sliding & 1:5 & N & SP (262k) & Instruct \\
Qwen 3  & Global  & -   & N & BPE (152k) & Reasoning \\
GPT-OSS & Sliding & 1:1 & Y & BPE (201K) & Reasoning \\
SmolLM 3 & Global & - & N & BPE (128k) & Reasoning \\
OLMo 2 & Global & - & N & BPE (100K) & Reasoning \\
Qwen 1.5 Chat & Global & - & N & BPE (152k) & Instruct \\
\bottomrule
\end{tabular*}
\end{table}

\newpage
\section{Language Group}
We form the dendrogram by applying hierarchical clustering with average linkage to the pairwise silhouette score matrices per layer.
\label{appendix-dendrograms-lang-group}
\vspace{-2em}

\begin{figure}[H]
    \centering
    \subfigure[Layer 5]{
        \includegraphics[width=0.31\textwidth]{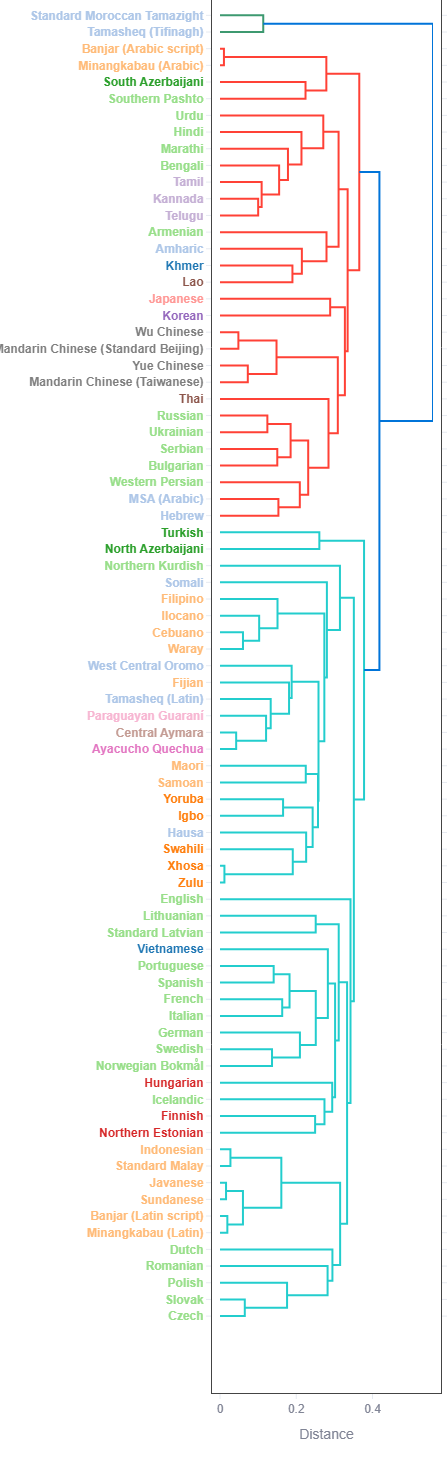}
        \label{fig:dendrogram-layer5-gemma-silhouette}
    }
    \hfill
    \subfigure[Layer 20]{
        \includegraphics[width=0.31\textwidth]{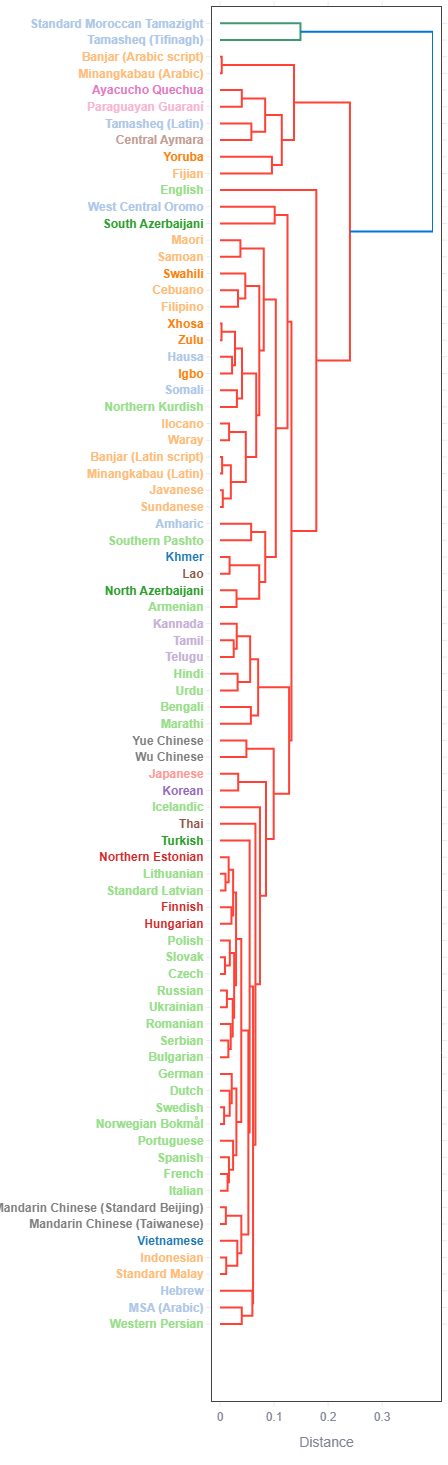}
        \label{fig:dendrogram-layer20-gemma-silhouette}
    }
    \hfill
    \subfigure[Layer 45]{
        \includegraphics[width=0.31\textwidth]{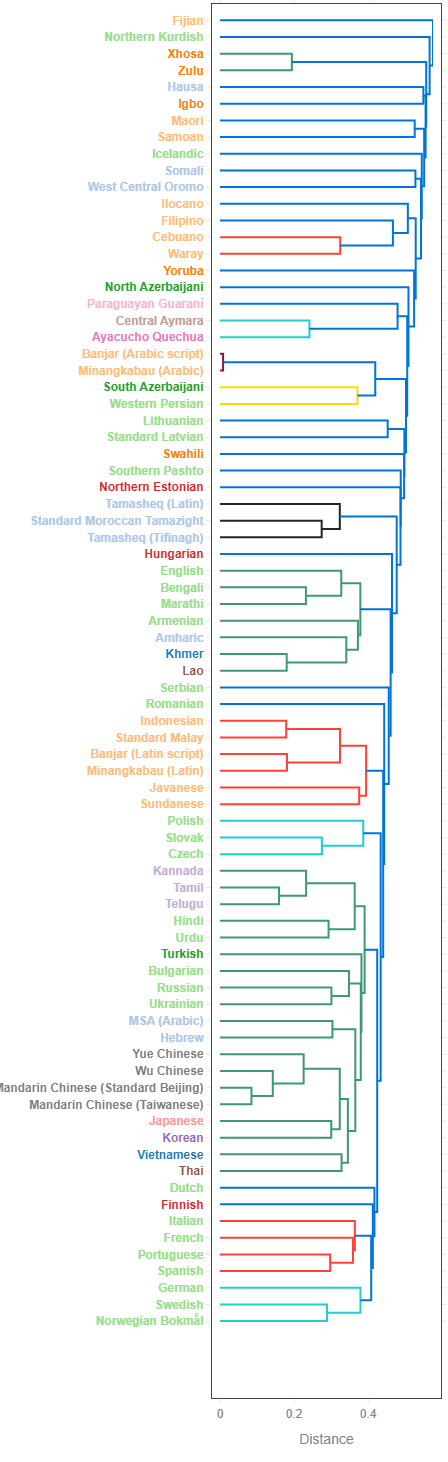}
        \label{fig:dendrogram-layer45-gemma-silhouette}
    }
    \hfill
    \subfigure[Color by Family]{
        \includegraphics[width=0.90\textwidth]{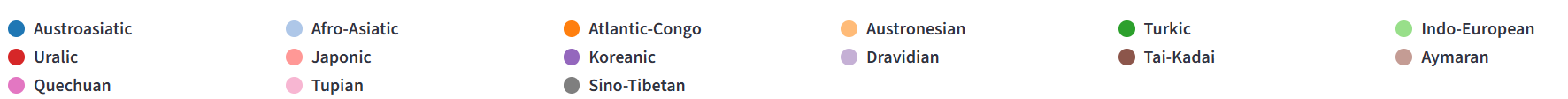}
        \label{fig:dendrogram-legend-gemma-silhouette}
    }
    \caption{Dendrogram results of gemma-3-12b-it. We sample (a) layer 5, (b) 20, and (c) 45 to represent early, middle, and late layers (peaks) respectively. (d) is the dendrogram y-axis text color legend based on family.}
    \label{fig:dendrogram-gemma-silhouette}
\end{figure}
\label{fig:dendrogram_gemma}

\begin{figure}[H]
    \centering
    \subfigure[Layer 2]{
        \includegraphics[width=0.31\textwidth]{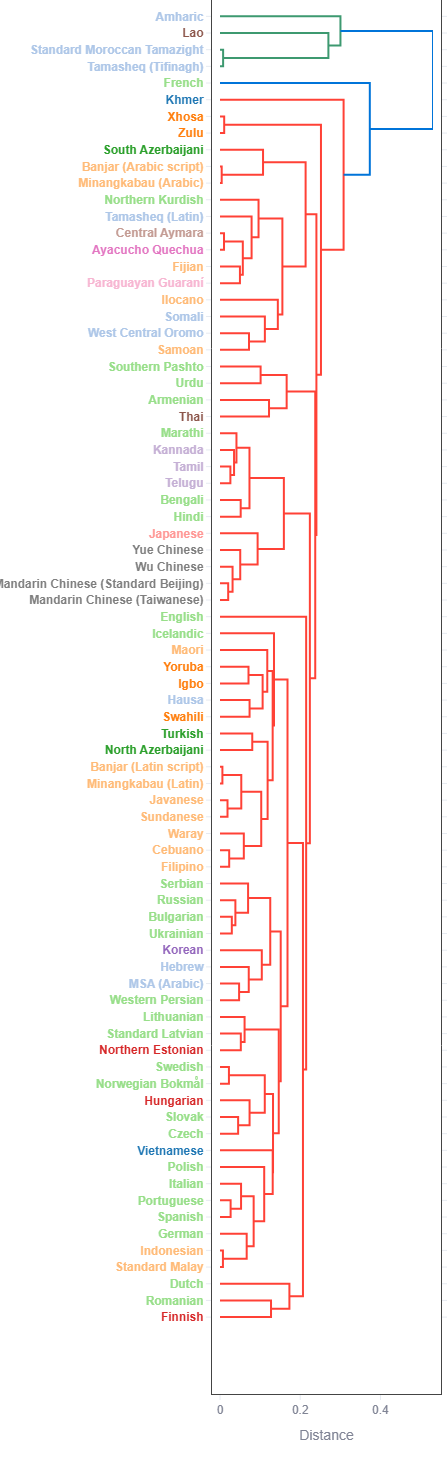}
        \label{fig:dendrogram-layer2-gpt-silhouette}
    }
    \hfill
    \subfigure[Layer 12]{
        \includegraphics[width=0.31\textwidth]{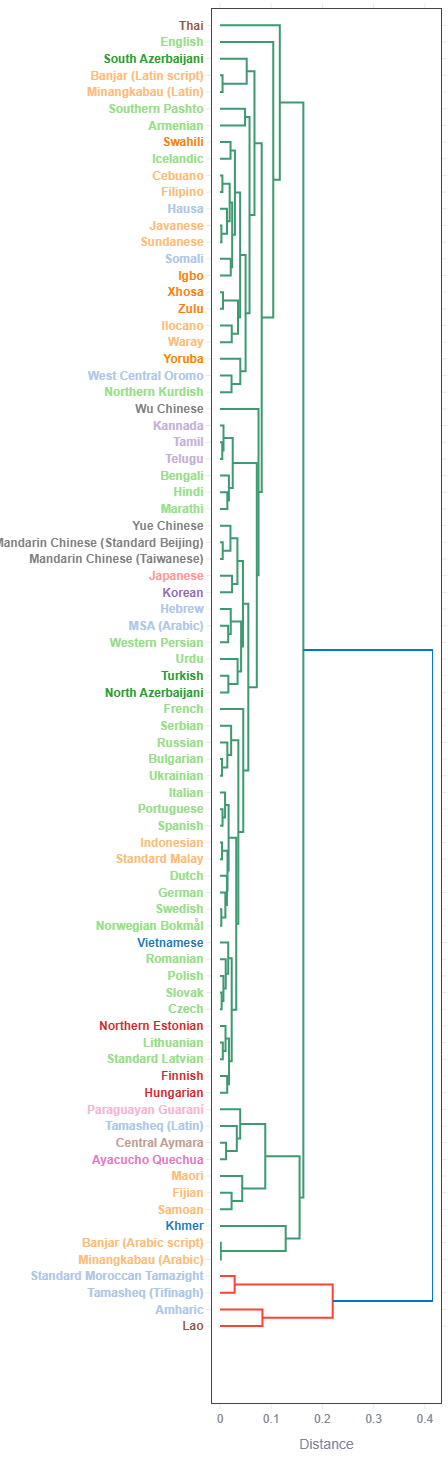}
        \label{fig:dendrogram-layer12-gpt-silhouette}
    }
    \hfill
    \subfigure[Layer 20]{
        \includegraphics[width=0.31\textwidth]{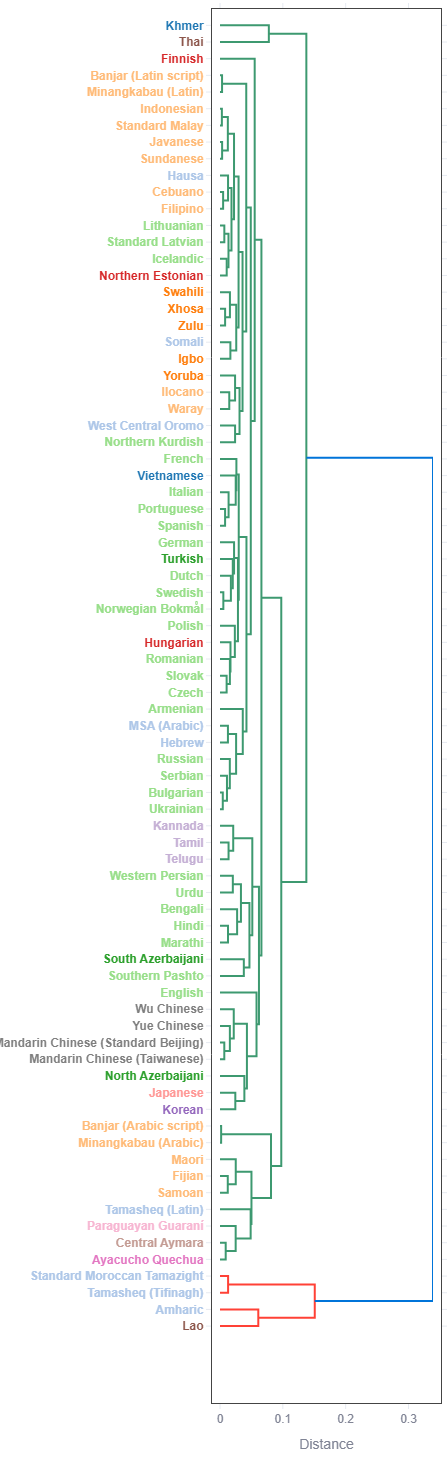}
        \label{fig:dendrogram-layer20-gpt-silhouette}
    }
    \hfill
    \subfigure[Color by Family]{
        \includegraphics[width=0.90\textwidth]{image/grouping/family_legend.png}
        \label{fig:dendrogram-legend-gpt-silhouette}
    }
    \caption{Dendrogram results of gpt-oss-20b. We sample (a) layer 2, (b) 12, and (c) 21 to represent early, middle, and late layers respectively. (d) is the dendrogram y-axis text color legend based on family.}
    \label{fig:dendrogram-gpt-silhouette}
\end{figure}

\label{fig:dendrogram_gpt}

\begin{figure}[H]
    \centering
    \subfigure[Layer 3]{
        \includegraphics[width=0.31\textwidth]{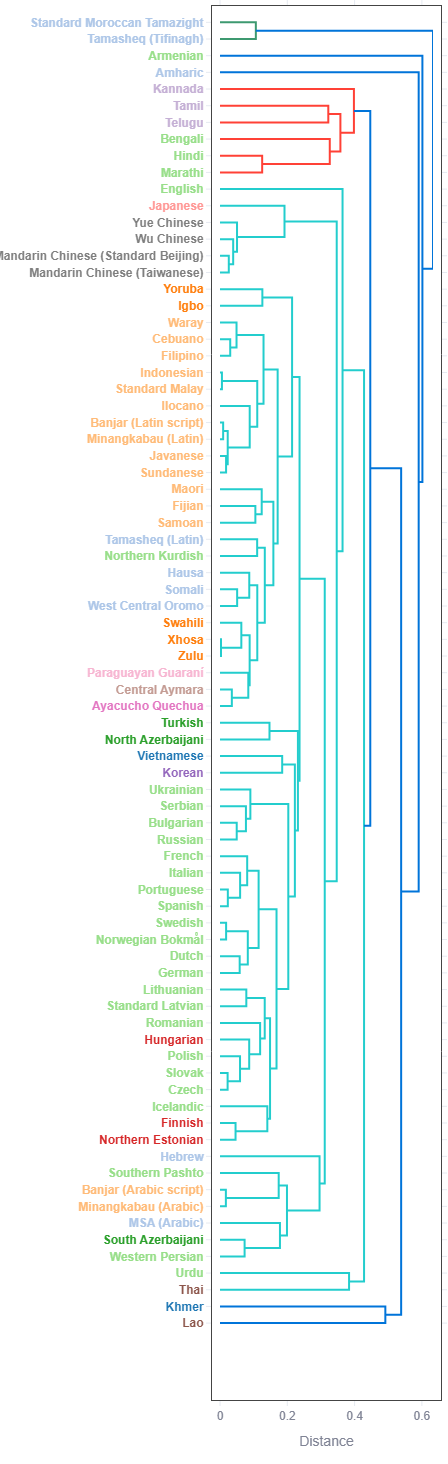}
        \label{fig:dendrogram-layer3-olmo2-silhouette}
    }
    \hfill
    \subfigure[Layer 11]{
        \includegraphics[width=0.31\textwidth]{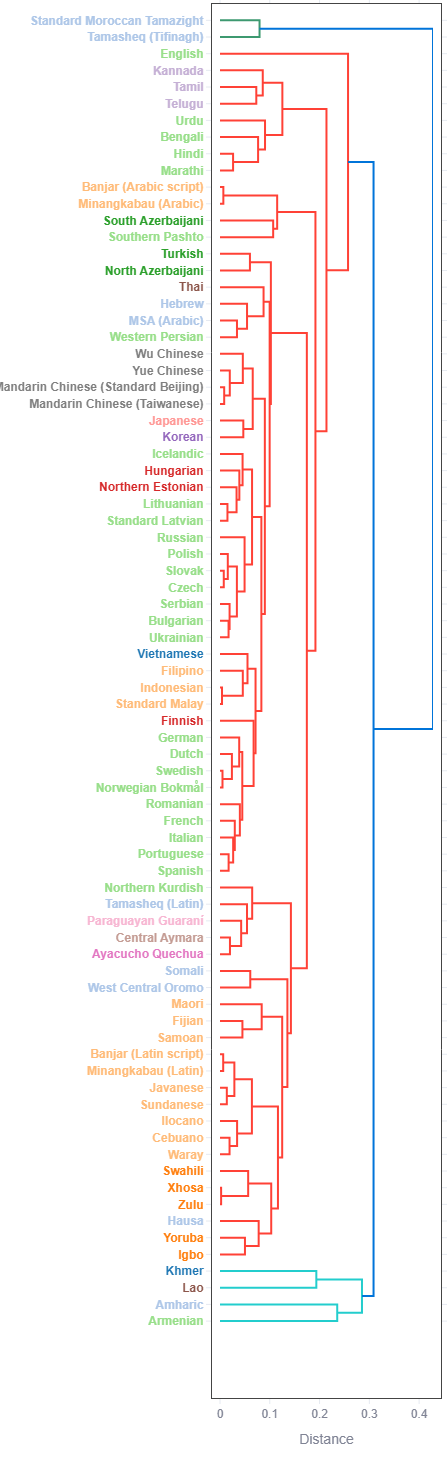}
        \label{fig:dendrogram-layer11-olmo2-silhouette}
    }
    \hfill
    \subfigure[Layer 36]{
        \includegraphics[width=0.31\textwidth]{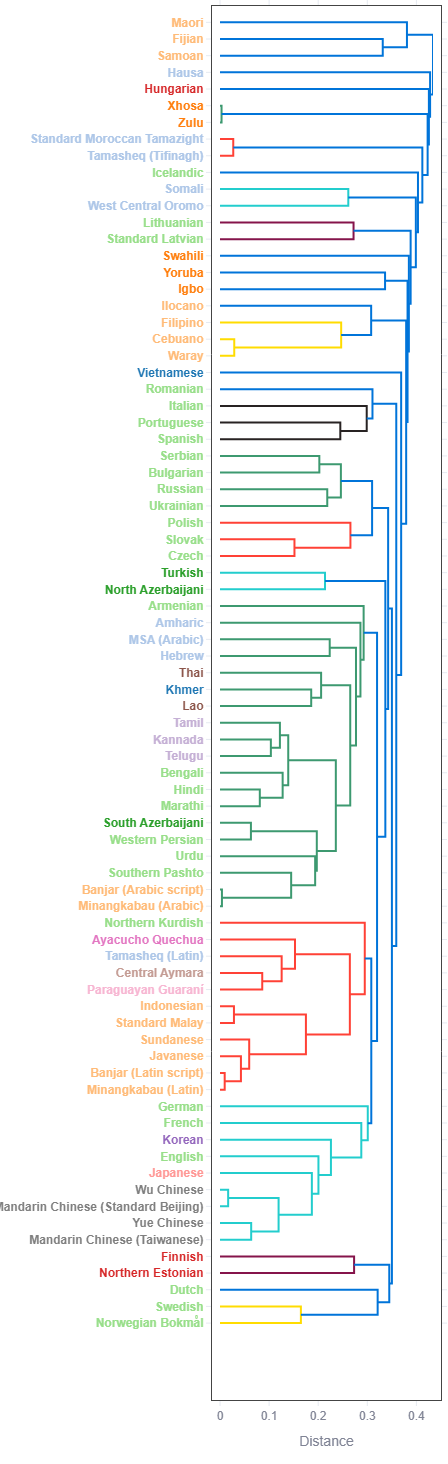}
        \label{fig:dendrogram-layer36-olmo2-silhouette}
    }
    \hfill
    \subfigure[Color by Family]{
        \includegraphics[width=0.90\textwidth]{image/grouping/family_legend.png}
        \label{fig:dendrogram-legend-olmo2-silhouette}
    }
    \caption{Dendrogram results of OLMo-2-1124-13B-Instruct. We sample (a) layer 3, (b) 11, and (c) 26 to represent early, middle, and late layers (peaks) respectively. (d) is the dendrogram y-axis text color legend based on family.}
    \label{fig:dendrogram-olmo2-silhouette}
\end{figure}

\begin{figure}[H]
    \centering
    \subfigure[Layer 5]{
        \includegraphics[width=0.31\textwidth]{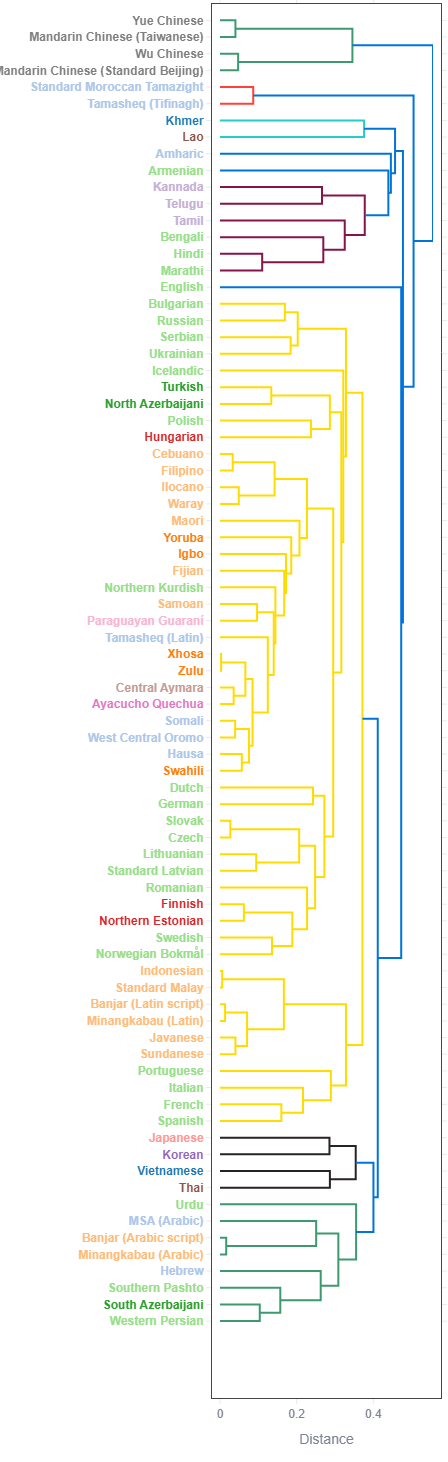}
        \label{fig:dendrogram-layer5-qwen-silhouette}
    }
    \hfill
    \subfigure[Layer 23]{
        \includegraphics[width=0.31\textwidth]{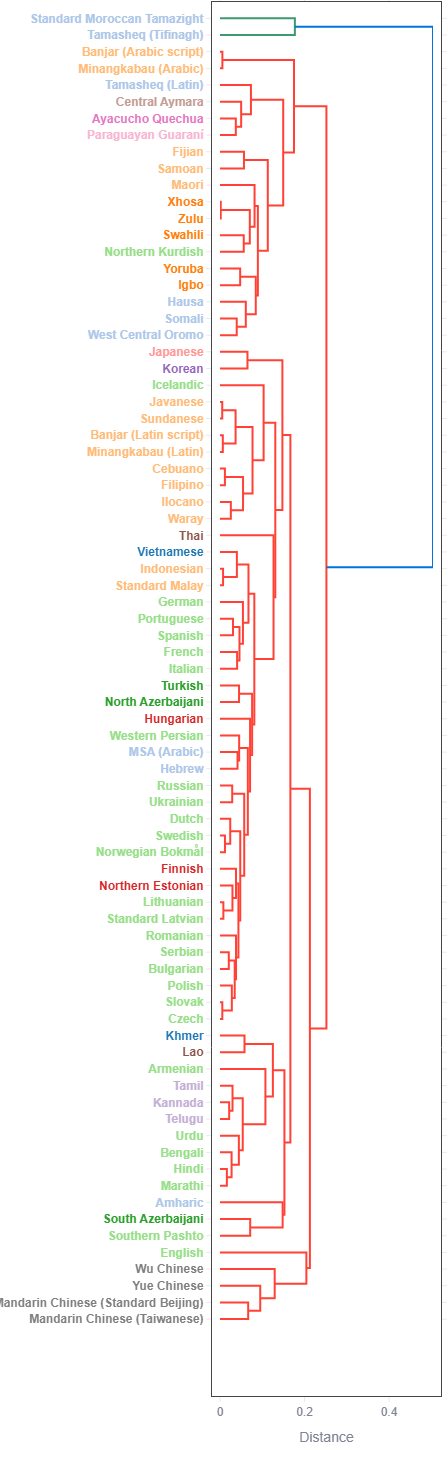}
        \label{fig:dendrogram-layer23-qwen-silhouette}
    }
    \hfill
    \subfigure[Layer 35]{
        \includegraphics[width=0.31\textwidth]{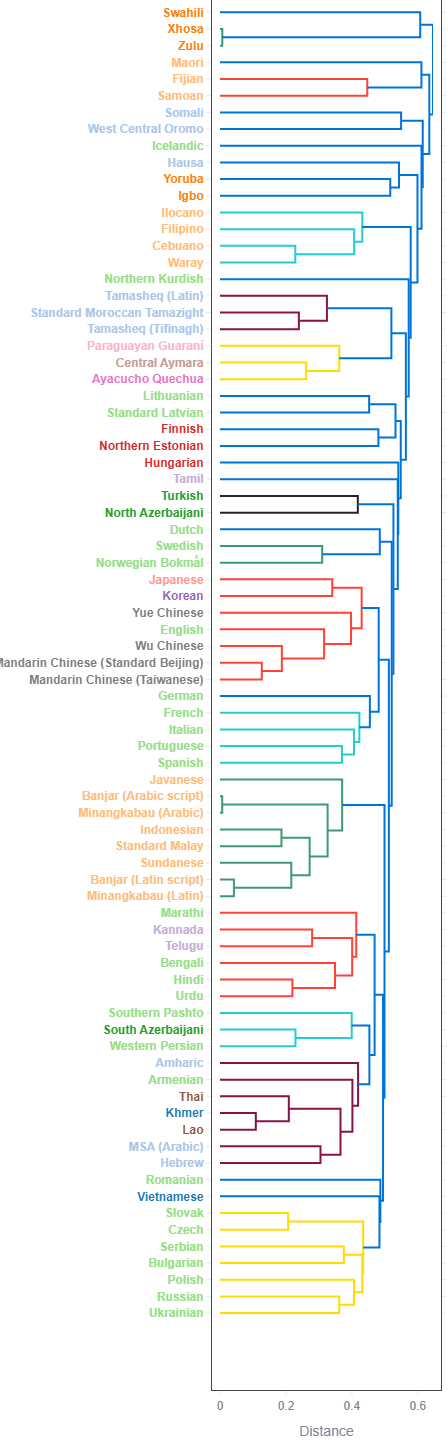}
        \label{fig:dendrogram-layer35-qwen-silhouette}
    }
    \hfill
    \subfigure[Color by Family]{
        \includegraphics[width=0.90\textwidth]{image/grouping/family_legend.png}
        \label{fig:dendrogram-legend-qwen-silhouette}
    }
    \caption{Dendrogram results of Qwen3-14B. We sample (a) layer 5, (b) 23, and (c) 35 to represent early, middle, and late layers (peaks) respectively. (d) is the dendrogram y-axis text color legend based on family.}
    \label{fig:dendrogram-qwen-silhouette}
\end{figure}

\begin{figure}[H]
    \centering
    \subfigure[Layer 2]{
        \includegraphics[width=0.31\textwidth]{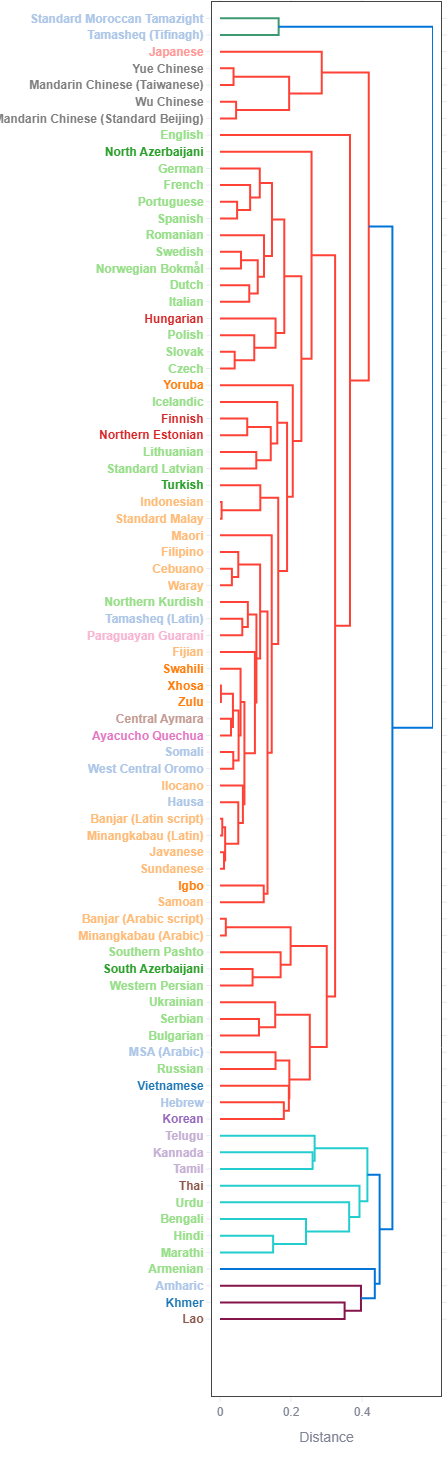}
        \label{fig:dendrogram-layer2-qwenmoe-silhouette}
    }
    \hfill
    \subfigure[Layer 15]{
        \includegraphics[width=0.31\textwidth]{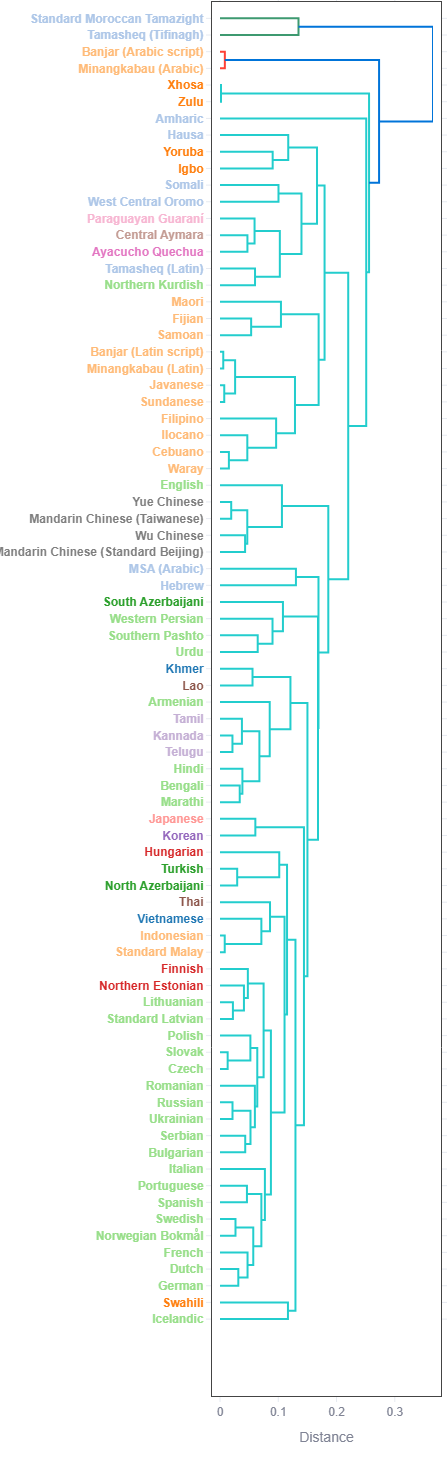}
        \label{fig:dendrogram-layer15-qwenmoe-silhouette}
    }
    \hfill
    \subfigure[Layer 21]{
        \includegraphics[width=0.31\textwidth]{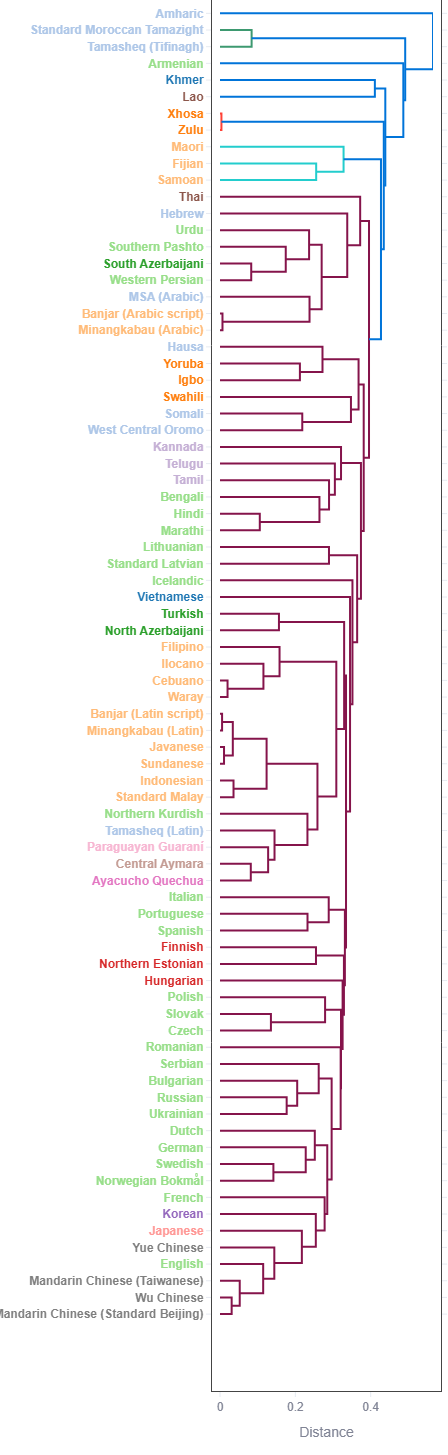}
        \label{fig:dendrogram-layer21-qwenmoe-silhouette}
    }
    \hfill
    \subfigure[Color by Family]{
        \includegraphics[width=0.90\textwidth]{image/grouping/family_legend.png}
        \label{fig:dendrogram-legend-qwenmoe-silhouette}
    }
    \caption{Dendrogram results of Qwen1.5-MoE-A2.7B-Chat. We sample (a) layer 2, (b) 15, and (c) 21 to represent early, middle, and late layers (peaks) respectively. (d) is the dendrogram y-axis text color legend based on family.}
    \label{fig:dendrogram-qwenmoe-silhouette}
\end{figure}

\begin{figure}[H]
    \centering
    \subfigure[Layer 3]{
        \includegraphics[width=0.31\textwidth]{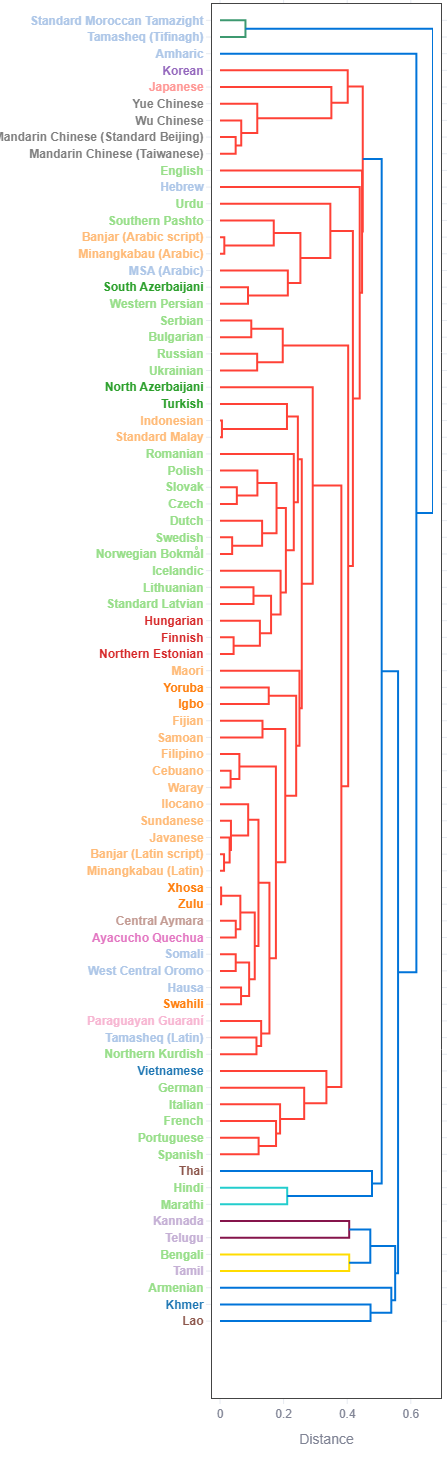}
        \label{fig:dendrogram-layer3-smol-silhouette}
    }
    \hfill
    \subfigure[Layer 17]{
        \includegraphics[width=0.31\textwidth]{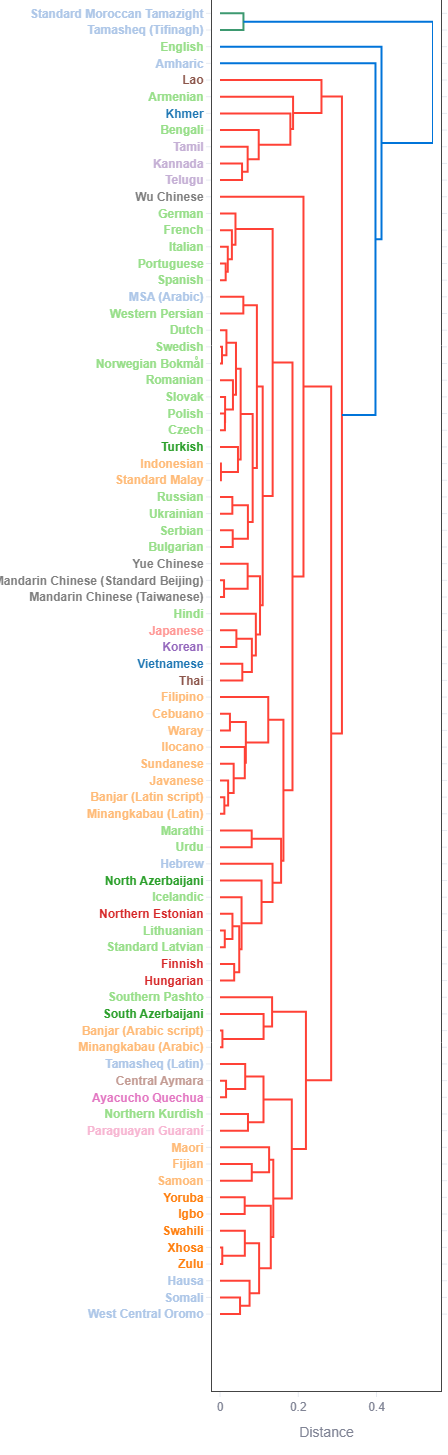}
        \label{fig:dendrogram-layer17-smol-silhouette}
    }
    \hfill
    \subfigure[Layer 32]{
        \includegraphics[width=0.31\textwidth]{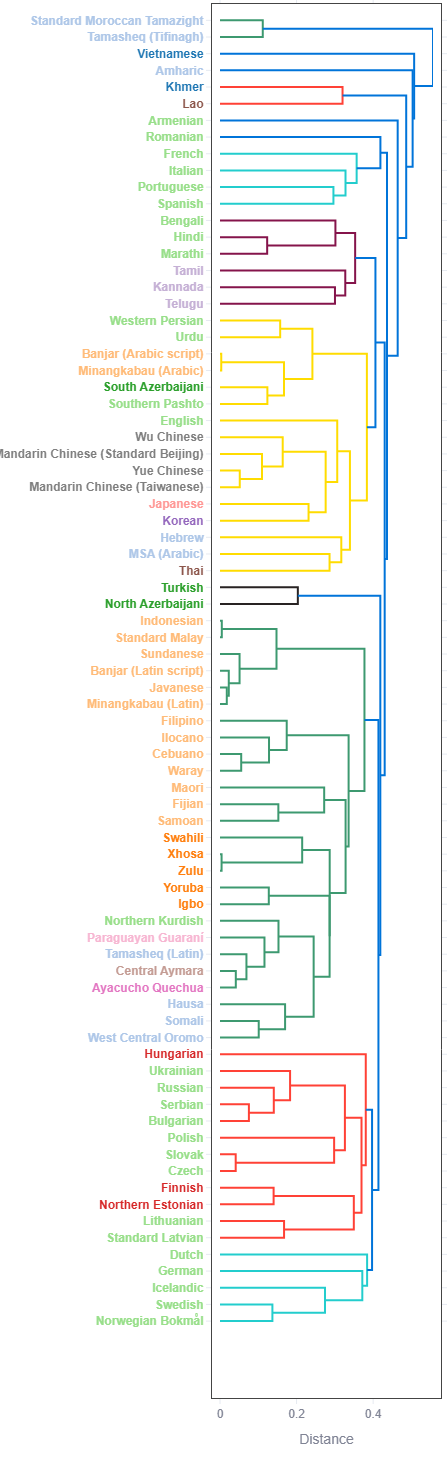}
        \label{fig:dendrogram-layer32-smol-silhouette}
    }
    \hfill
    \subfigure[Color by Family]{
        \includegraphics[width=0.90\textwidth]{image/grouping/family_legend.png}
        \label{fig:dendrogram-legend-smol-silhouette}
    }
    \caption{Dendrogram results of SmolLM3-3B. We sample (a) layer 3, (b) 17, and (c) 32 to represent early, middle, and late layers (peaks) respectively. (d) is the dendrogram y-axis text color legend based on family.}
    \label{fig:dendrogram-smol-silhouette}
\end{figure}

\end{document}